\documentclass[10pt,twocolumn,letterpaper]{article}
\usepackage[pagenumbers]{cvpr}

\usepackage{microtype}

\usepackage{xspace}
\newcommand{\method}{Lightning Vision\xspace}
\newcommand{\papertitle}{\method: A Roadmap to the Accuracy-Efficiency Frontier of Reasoning Vision-Language Models through On-Policy Distillation}

\definecolor{plancolor}{rgb}{0.08,0.28,0.58}

\newcommand{\Takeaway}[1]{\par\smallskip\noindent\fbox{\parbox{0.96\linewidth}{\small\textbf{Takeaway.}\ #1}}\par\smallskip}

\usepackage{colortbl}
\usepackage{multirow}

\definecolor{cvprblue}{rgb}{0.21,0.49,0.74}
\usepackage[breaklinks,colorlinks,allcolors=cvprblue]{hyperref}

\title{\papertitle}
\author{%
  Yecheng Wu\textsuperscript{1}\qquad
  Song Han\textsuperscript{1,2}\qquad
  Han Cai\textsuperscript{2}\\[3pt]
  \textsuperscript{1}Massachusetts Institute of Technology\qquad
  \textsuperscript{2}NVIDIA%
}
\hypersetup{pdftitle={\papertitle},pdfauthor={Yecheng Wu, Song Han, Han Cai}}

\makeatletter
\renewcommand{\@maketitle}{%
  \vspace*{22pt}
  \begin{center}
    \parbox{.96\linewidth}{\centering\fontsize{16}{19}\selectfont\bfseries \@title}\par
    \vspace{18pt}
    {\large\begin{tabular}{c}\@author\end{tabular}\par}
    \vspace{6pt}
  \end{center}%
}
\makeatother

\begin{document}
\maketitle
\begin{abstract}
Reasoning vision-language models (VLMs) can generate long reasoning traces while still misinterpreting image content.
We build a roadmap for improving their accuracy and efficiency with on-policy distillation (OPD), comparing candidate supervision signals and their combination under matched training.
First, accuracy benefits from supervision that captures differences in visual understanding, whereas pairs of models before and after post-training mostly reflect changes in textual reasoning and often fail to improve visual performance.
Second, visual reasoning contains repeated checks of uncertain image content and is more compressible than text-only reasoning, with smaller accuracy losses under the same concise-instruction training recipe.
Third, unlike in the text recipe, the visual accuracy signal concentrates in the opening of the trace, where the model reads the image, while the efficiency signal is spread more evenly.
Joint training retains most of the benefits of each signal.
These findings lead to \method, an OPD recipe that jointly distills the visual accuracy and efficiency signals.
Across six students and five benchmarks, this recipe improves average accuracy by 1.54 percentage points and reduces generated tokens by 21.2\% relative to the starting models.
Compared with other post-training methods, it achieves state-of-the-art trade-offs between accuracy and response length. Code is released at \url{https://github.com/jet-ai-projects/Lightning-Vision}.
\end{abstract}

\section{Introduction}
\label{sec:intro}

\begin{figure*}[t]
\centering
\includegraphics[width=\textwidth]{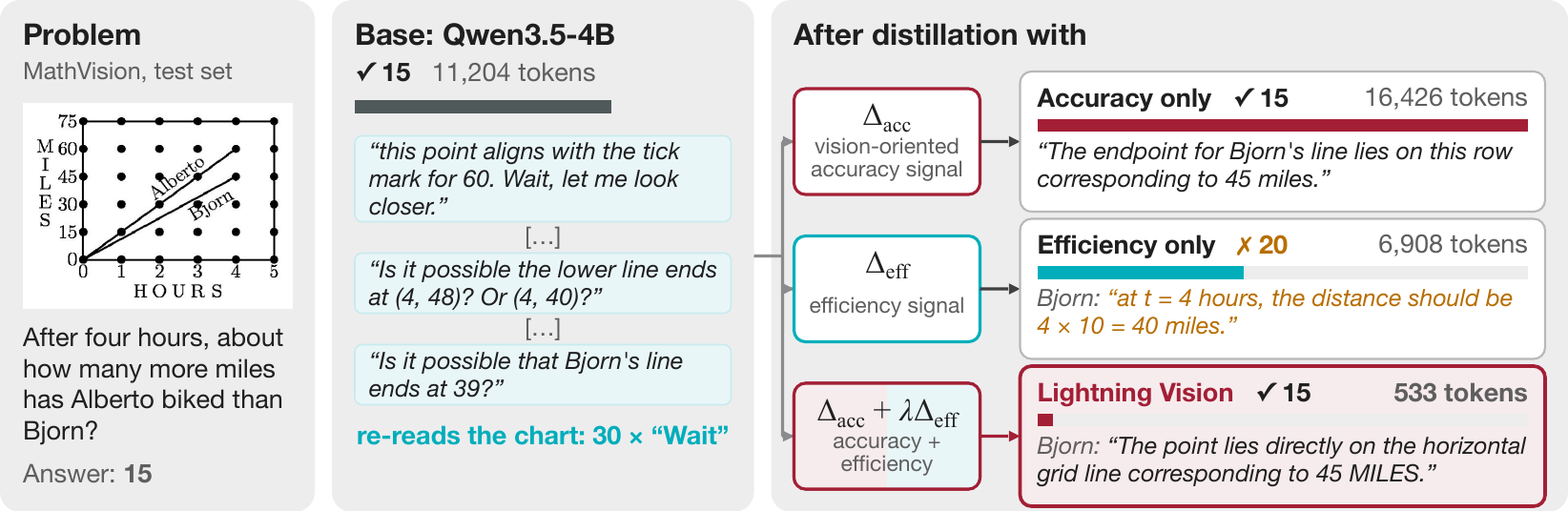}
\caption{\textbf{Overview of \method.}
We improve visual reasoning accuracy with a vision-oriented signal $\Delta_{\mathrm{acc}}$ that strengthens the use of image content.
Visual reasoning also offers greater compression potential than text-only reasoning, which we exploit with an efficiency signal $\Delta_{\mathrm{eff}}$ that encourages concise responses.
By jointly distilling these complementary signals, \method improves visual reasoning accuracy while reducing the number of generated tokens.}
\label{fig:overview}
\end{figure*}

Reasoning vision-language models (VLMs) solve complex visual tasks by combining visual understanding with extended chains of thought.
Reinforcement learning with verifiable rewards and supervised fine-tuning on teacher-generated traces have strengthened this reasoning~\cite{bai2025qwen3vltechnicalreport,sarch2026vero,lin2026mmfinereasonclosingmultimodalreasoning}.
Yet these models can generate long traces while still misreading the image, paying a high inference cost without securing the answer.
We seek a post-training method that improves their accuracy while reducing the number of generated tokens.

On-policy distillation (OPD) offers a route to this goal by using a teacher's predictions to supervise responses sampled from the student.
Lightning Weave~\cite{wu2026lightningweaveimprovingaccuracyefficiency} shows that OPD can make text LLMs both more accurate and more concise by combining capabilities learned by different specialists.
It represents each capability with an \emph{anchor pair} consisting of a model before and after specialized post-training.
We ask how to select and combine anchor pairs that extend these gains to visual reasoning.

We approach this question as a roadmap: we first choose an accuracy anchor, then an efficiency anchor, and finally test how the two interact when combined.
At each step, we compare candidates on two students with the same data and update budget, and analyze the distillation signals and reasoning traces to explain the outcome.
The study yields three findings, one for each step of the roadmap.

(1)~\emph{The accuracy anchor should encode visual understanding capability rather than reasoning capability.}
Following the LLM recipe~\cite{wu2026lightningweaveimprovingaccuracyefficiency}, we pair models before and after post-training, but these anchors fail to improve accuracy in most cases.
Signal analysis shows that these pairs mainly capture changes in textual reasoning rather than differences in visual understanding.
Yet both students are least accurate on the easiest MathVision level.
Our error analysis shows that the bottleneck lies in reading the image rather than in reasoning over it.
To target this bottleneck, we compare several visual contrasts and select the simplest effective one, formed by the student's own predictions on the original image and on a black image, following VCSD~\cite{liang2026visualcontrastiveselfdistillation}.
Distilling this contrast alone improves MathVision accuracy by 1.19 and 2.54 percentage points on the two students.

(2)~\emph{Visual reasoning has greater compression potential than text-only reasoning.}
Our trace analysis shows that models can spend thousands of tokens rechecking their interpretation of an image, even on elementary problems and after reaching the answer.
This suggests that lengthy traces can reflect visual uncertainty rather than the difficulty of the reasoning itself.
We therefore apply a simple concise-instruction signal~\cite{sang2026crispcompressedreasoningiterative} with the same training recipe to visual and text-only tasks.
On both students, visual responses shrink more with smaller accuracy losses than text-only responses.
We also find that concise signals transfer within a model family, and the most effective signal does not always come from the student itself.

(3)~\emph{Joint training retains the complementary benefits of accuracy and efficiency anchors.}
Our signal analysis shows that, in the visual recipes, the accuracy signal concentrates in the opening of the reasoning trace, where the model reads the image, and the efficiency signal is spread more evenly across it.
In the text recipe, by contrast, the accuracy and efficiency signals are distributed similarly across the trace.
We then test a simple weighted combination by comparing joint training with matched single-objective controls.
With the concise source and coefficient held fixed, joint training largely retains accuracy-only performance and approaches efficiency-only response lengths.
These results lead us to combine the two signals in a single distillation target.

Together, these findings yield \method, an OPD recipe for accurate and concise visual reasoning.
The recipe combines the student's original-versus-black image contrast with a concise-instruction contrast from a model in the same family (\cref{fig:overview}). We conduct comprehensive experiments to demonstrate the effectiveness of \method. Across six students and five benchmarks, it improves average accuracy by 1.54 percentage points and reduces generated tokens by 21.2\% relative to the starting models.
Compared with other post-training methods under the same evaluation protocol, it achieves state-of-the-art trade-offs between accuracy and response length. These results establish \method as a new and effective route to the accuracy-efficiency frontier of reasoning VLMs.

\section{Related Work}
\label{sec:related}

\subsection{On-Policy Distillation}
\label{sec:related-opd}

Building on distribution- and sequence-level distillation~\cite{hinton2015distillingknowledgeneuralnetwork,kim-rush-2016-sequence}, OPD provides token-level teacher feedback on student-generated trajectories, reducing the mismatch between training and inference~\cite{pmlr-v15-ross11a,ICLR2024_5be69a58,ICLR2024_8ac015d4}.
Recent work refines objectives and data reuse~\cite{wen-etal-2023-f,pmlr-v235-ko24c}, analyzes teacher compatibility and the quality of token-level supervision~\cite{li2026rethinkingonpolicydistillationlarge,armandpour2026unmaskingonpolicydistillationhelps}, and examines the role of data coverage~\cite{fu2026rethinkingonpolicydistillationlarge}.
Extensions derive self-supervision from reference solutions, feedback, or negative contexts~\cite{pmlr-v306-zhao26be,pmlr-v306-hubotter26a,pei2026negativeselfdistillationlearningreason}, study weak-to-strong transfer~\cite{pmlr-v235-burns24b,feng2026weaktostronggeneralizationdirectonpolicy}, and combine complementary teachers~\cite{ma2026mopdmultiteacheronpolicydistillation,gao2026openmopddiagnosingfixingcapability}.
Offline variants improve training efficiency~\cite{wu2026lightningopdefficientposttraining}, and cross-teacher analyses mitigate the style bias mixed into distillation signals~\cite{wu2026lightningopd20mitigating}.
Reasoning efficiency is pursued through token budgets, length-aware optimization, decoding interventions, and concise-instruction distillation~\cite{han-etal-2025-token,aggarwal2025l,wang-etal-2025-wait,sang2026crispcompressedreasoningiterative}.
Lightning Weave~\cite{wu2026lightningweaveimprovingaccuracyefficiency} composes accuracy and efficiency policy shifts in a single offline distillation target for text LLMs.
We adopt this formulation and study which anchors extend it to accurate and concise visual reasoning.

\subsection{Reasoning Vision-Language Models}
\label{sec:related-reasoning-vlms}

Multimodal pretraining and visual instruction tuning connect visual representations to language models and establish general-purpose VLMs~\cite{pmlr-v202-li23q,NEURIPS2023_6dcf277e,Liu_2024_CVPR,Lin_2024_CVPR}.
Building on chain-of-thought reasoning~\cite{NEURIPS2022_9d560961}, post-training develops explicit deliberation through curated reasoning traces~\cite{NEURIPS2025_2b0c4fc1,lin2026mmfinereasonclosingmultimodalreasoning} and reinforcement learning~\cite{bai2025qwen3vltechnicalreport,NEURIPS2025_2c84844a,sarch2026vero}.
Visual representations can still miss evidence needed for reliable reasoning~\cite{Tong_2024_CVPR}, motivating contrastive decoding~\cite{Leng_2024_CVPR}, visual operations~\cite{NEURIPS2024_fb820110,NEURIPS2025_0c38f547}, and training with transformed evidence~\cite{Zhang_2026_CVPR}.
Visual distillation constructs supervision using crops, augmented views, and image contrasts~\cite{yuan2026visionopdlearningfinedetails,li2026selfsupervisedvisualonpolicydistillation,liang2026visualcontrastiveselfdistillation}, while other approaches prioritize visual-grounding gradients~\cite{pmlr-v306-yoon26f}.
Visual and prompt contrasts also provide signals for reasoning compression~\cite{luo-etal-2026-vig,ruan2026contrastiveonpolicydistillation}.
Unlike these methods, which target either visual accuracy or reasoning compression, we study how to choose and combine both kinds of signals.

\section{Experimental Setup}
\label{sec:setup}

\noindent\textbf{Models and data.}
We compare anchor designs on Qwen3-VL-4B-Thinking~\cite{bai2025qwen3vltechnicalreport} and Qwen3.5-4B~\cite{qwen3.5}, and evaluate the final recipe on six students from the Qwen3-VL and Qwen3.5 families, spanning 2B to 9B.
Each distillation run uses 2{,}880 prompts, sampled from ViRL39K~\cite{NEURIPS2025_2c84844a} for visual tasks or the Skywork-OR1~\cite{he2025skyworkopenreasoner1} math subset adopted by Lightning Weave~\cite{wu2026lightningweaveimprovingaccuracyefficiency} for text controls.

\smallskip
\noindent\textbf{Training protocol.}
We collect eight responses per prompt from each initial student, capped at 2{,}048 tokens.
Frozen anchor models score these fixed responses, and Lightning Weave's offline distillation objective trains the student on the resulting scores.
We optimize the student with AdamW at a learning rate of $2\times10^{-6}$ for 90 updates of 32 prompts each, a single pass over the 2{,}880 prompts.

\smallskip
\noindent\textbf{Evaluation.}
We evaluate anchor choices on the full MathVision test set~\cite{NEURIPS2024_ad0edc7d}.
Final evaluation uses We-Math~\cite{qiao-etal-2025-math}, MMMU~\cite{Yue_2024_CVPR}, LogicVista~\cite{xiao2024logicvistamultimodalllmlogical}, MathVista~\cite{ICLR2024_663bce02}, and MathVision~\cite{NEURIPS2024_ad0edc7d}.
We report accuracy and mean output tokens on each benchmark, together with their averages over the five benchmarks.
Evaluation allows up to 40{,}960 generated tokens per response, and a frozen Qwen3.5-9B model extracts visual-task answers.
Training and benchmark details are provided in the supplementary material.

\suppressfloats[t]

\section{Choosing an Accuracy Anchor}
\label{sec:accuracy}

\begin{table}[t]
\centering
\captionsetup{skip=4pt,justification=raggedright,singlelinecheck=false}
\caption{\textbf{Post-training anchor comparison on MathVision.} Accuracy (\%, $\uparrow$) by difficulty. Post-training anchors rarely improve overall accuracy over the base model.}
\label{tab:post-anchors}
\small
\setlength{\tabcolsep}{2.2pt}
\renewcommand{\arraystretch}{1.12}
\begin{tabular}{>{\raggedright\arraybackslash}p{.42\columnwidth}*{6}{>{\raggedleft\arraybackslash}p{\dimexpr(.58\columnwidth-14\tabcolsep)/6\relax}}}
\toprule
Post-trained model & L1 & L2 & L3 & L4 & L5 & \textbf{All} \\
\midrule
\multicolumn{7}{l}{\textit{Student Qwen3-VL-4B-Thinking}} \\
\midrule
\rowcolor{black!5}
Base & 57.0 & 61.4 & \textbf{63.5} & \textbf{62.7} & \textbf{63.2} & \textbf{62.2} \\
Klear-Reasoner-8B & \textbf{57.4} & 58.0 & 57.0 & 61.4 & 55.3 & 58.1 \\
Qwen3.5-9B & 56.5 & \textbf{61.7} & 62.8 & 61.9 & 58.5 & 60.8 \\
MMFineReason-2B & 53.2 & 61.5 & 60.6 & 62.2 & 61.4 & 60.9 \\
\midrule
\multicolumn{7}{l}{\textit{Student Qwen3.5-4B}} \\
\midrule
\rowcolor{black!5}
Base & 67.5 & 71.4 & 75.1 & 75.2 & 73.2 & 73.2 \\
Klear-Reasoner-8B & 60.8 & 62.1 & 58.8 & 57.2 & 55.7 & 58.6 \\
Qwen3.5-9B & \textbf{69.6} & \textbf{73.2} & \textbf{77.0} & \textbf{79.6} & \textbf{76.3} & \textbf{76.1} \\
MMFineReason-2B & 60.3 & 62.3 & 65.3 & 66.9 & 60.5 & 63.6 \\
\bottomrule
\end{tabular}
\end{table}

We begin by asking which capability an accuracy anchor should transfer to a reasoning VLM.
We compare anchor pairs on MathVision, reporting overall accuracy and results across its five difficulty levels.
L1--L5 indicate increasing difficulty, and All denotes full-test accuracy.

\subsection{Post-training gains do not reliably transfer}
\label{sec:acc-expert}

The LLM recipe suggests using the difference between a model before and after post-training as the accuracy signal~\cite{feng2026weaktostronggeneralizationdirectonpolicy,wu2026lightningweaveimprovingaccuracyefficiency}.
For each student-generated prefix, the pair supplies the log-probability difference $\Delta_{\mathrm{BP}}=\log\pi_{\mathrm{post}}-\log\pi_{\mathrm{pre}}$.
We compare anchors from text reasoning, general multimodal post-training, and specialized visual reasoning.
For text reasoning, we use the Qwen3-8B-Base to Klear-Reasoner-8B~\cite{su2026klearreasoneradvancingreasoningcapability} pair adopted by Lightning Weave~\cite{wu2026lightningweaveimprovingaccuracyefficiency}.
The multimodal contrasts are Qwen3.5-9B-Base to Qwen3.5-9B~\cite{qwen3.5} for general post-training, and Qwen3-VL-2B-Instruct to MMFineReason-2B~\cite{lin2026mmfinereasonclosingmultimodalreasoning} for visual-reasoning specialization.
The text-only Klear pair uses text-math prompts, while the multimodal pairs use visual prompts.

\Cref{tab:post-anchors} shows that post-training contrasts rarely improve visual reasoning accuracy.
Our signal analysis indicates that they mainly alter language-side reasoning behavior and response style.
For the multimodal pairs, image-dependent changes account for only 25--31\% of the total absolute component magnitude, as detailed in the supplementary material.
To find a better target for the accuracy anchor, we next examine where the students fail.

\subsection{Simple problems expose a visual bottleneck}
\label{sec:acc-diagnosis}

\begin{figure}[t]
\centering
\includegraphics[width=\columnwidth]{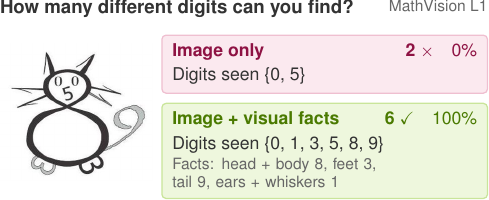}
\caption{\textbf{Visual facts resolve a simple counting error.} On this MathVision L1 example~\cite{NEURIPS2024_ad0edc7d}, Qwen3-VL-4B-Thinking misses most of the digits from the image alone. Describing the digit shapes lets it recover the correct count.}
\label{fig:visual-fact-case}
\end{figure}

\Cref{tab:post-anchors} also shows that both students are least accurate on L1, the easiest MathVision level.
Many of these problems require only basic operations such as counting once the visual content is correctly identified.
\Cref{tab:visual-facts} shows that supplying model-generated visual descriptions greatly improves accuracy on missed questions, even without the image.
For example, describing the overlooked digit shapes in \cref{fig:visual-fact-case} restores the correct count.
These results agree with prior reports of failures on elementary visual tasks~\cite{Tong_2024_CVPR} and of gains from explicit visual facts~\cite{liu2026betterteachersupervisionenough}.
The accuracy anchor should therefore prioritize extracting and using visual information over improving general reasoning capabilities.

\Takeaway{\textbf{Post-training contrasts used in LLMs primarily target reasoning, whereas visual understanding is often the bottleneck for VLMs. This mismatch limits their effectiveness as accuracy anchors.}}

\begin{table}[t]
\centering
\captionsetup{skip=4pt,justification=raggedright,singlelinecheck=false}
\caption{\textbf{Effect of supplying generated visual descriptions.} MathVision accuracy (\%) on 36 questions selected from repeated failures of Qwen3-VL-4B-Thinking. Model-generated descriptions greatly improve accuracy.}
\label{tab:visual-facts}
\small
\setlength{\tabcolsep}{4pt}
\renewcommand{\arraystretch}{1.12}
\begin{tabular}{>{\raggedright\arraybackslash}p{.30\columnwidth}>{\raggedright\arraybackslash}p{.45\columnwidth}>{\raggedleft\arraybackslash}p{\dimexpr.25\columnwidth-6\tabcolsep\relax}}
\toprule
Image & Added description & Acc. $\uparrow$ \\
\midrule
\multicolumn{3}{l}{\textit{Qwen3-VL-4B-Thinking}} \\
\midrule
\rowcolor{black!5}
Original & None & 5.9 \\
None & Generated & 88.2 \\
Original & Generated & \textbf{88.9} \\
\midrule
\multicolumn{3}{l}{\textit{Qwen3.5-4B}} \\
\midrule
\rowcolor{black!5}
Original & None & 30.6 \\
None & Generated & 83.7 \\
Original & Generated & \textbf{89.2} \\
\bottomrule
\end{tabular}
\end{table}

\begin{table}[t]
\centering
\captionsetup{skip=4pt,justification=raggedright,singlelinecheck=false}
\caption{\textbf{Visual anchor comparison on MathVision.} Accuracy (\%, $\uparrow$) by difficulty. Original/black rows vary the scoring model. The pruned-encoder and original/black anchors improve overall accuracy on both students.}
\label{tab:visual-anchors}
\small
\setlength{\tabcolsep}{2.2pt}
\renewcommand{\arraystretch}{1.12}
\begin{tabular}{>{\raggedright\arraybackslash}p{.42\columnwidth}*{6}{>{\raggedleft\arraybackslash}p{\dimexpr(.58\columnwidth-14\tabcolsep)/6\relax}}}
\toprule
Accuracy anchor & L1 & L2 & L3 & L4 & L5 & \textbf{All} \\
\midrule
\multicolumn{7}{l}{\textit{Student Qwen3-VL-4B-Thinking}} \\
\midrule
\rowcolor{black!5}
Base & 57.0 & 61.4 & 63.5 & 62.7 & 63.2 & 62.2 \\
Pruned encoder & 55.7 & 64.0 & 64.8 & 64.6 & 63.2 & 63.5 \\
Cropped view & 38.4 & 42.4 & 45.4 & 50.0 & 52.9 & 47.1 \\
Degraded rollouts & 54.0 & 59.9 & 61.9 & 63.9 & 59.4 & 60.8 \\
\addlinespace[2pt]
\multicolumn{7}{l}{\textit{Scoring model for original/black}} \\
\addlinespace[1pt]
Qwen3.5-9B & 56.1 & 63.8 & 65.2 & \textbf{66.0} & 61.4 & 63.5 \\
Qwen3-VL-32B-Thinking & 56.5 & \textbf{66.3} & 64.1 & 64.5 & \textbf{64.0} & \textbf{64.1} \\
Student & \textbf{59.9} & 63.7 & \textbf{65.5} & 64.8 & 60.7 & 63.4 \\
\midrule
\multicolumn{7}{l}{\textit{Student Qwen3.5-4B}} \\
\midrule
\rowcolor{black!5}
Base & 67.5 & 71.4 & 75.1 & 75.2 & 73.2 & 73.2 \\
Pruned encoder & 67.1 & 73.2 & 76.2 & 79.4 & \textbf{75.7} & 75.5 \\
Cropped view & 38.0 & 40.1 & 47.5 & 54.3 & 57.0 & 49.0 \\
Degraded rollouts & 62.9 & 70.1 & 74.2 & 77.2 & 73.0 & 72.9 \\
\addlinespace[2pt]
\multicolumn{7}{l}{\textit{Scoring model for original/black}} \\
\addlinespace[1pt]
Qwen3.5-9B & 67.5 & 72.5 & \textbf{77.5} & \textbf{80.7} & 75.3 & \textbf{75.9} \\
Qwen3-VL-32B-Thinking & 67.5 & 72.9 & 76.2 & 78.9 & 73.1 & 74.8 \\
Student & \textbf{70.0} & \textbf{73.8} & 76.0 & 79.4 & 75.1 & 75.8 \\
\bottomrule
\end{tabular}
\end{table}

\subsection{Visual contrasts provide effective anchors}
\label{sec:acc-seeing}

To strengthen the extraction and use of visual information, we explore several ways to construct visual contrasts.
These include original-versus-black image pairs following VCSD~\cite{liang2026visualcontrastiveselfdistillation} and contrasts between intact and pruned vision encoders on the same image, inspired by WISD~\cite{wu2026weakenstrengthenweakeninginducedonpolicy}.
We also consider crop-conditioned supervision inspired by Vision-OPD~\cite{yuan2026visionopdlearningfinedetails} and degraded-view student rollouts scored by a clean-image teacher, inspired by S$^2$VOPD~\cite{li2026selfsupervisedvisualonpolicydistillation}.
For the original-versus-black pair, we compare signals from the student, Qwen3.5-9B, and Qwen3-VL-32B-Thinking.

\Cref{tab:visual-anchors} shows that cropped-view supervision and degraded-view rollouts do not improve accuracy, whereas the encoder and image contrasts improve it on both students.
The image contrast is effective with every scoring model, and the larger scoring models provide no consistent advantage over the student.
These results show that some visual contrasts provide effective accuracy anchors.

\paragraph{Final accuracy anchor.}
We select the student's original-versus-black pair because it needs no additional model and performs on par with larger scoring models.
Let $\pi_0$ denote the frozen base model, $I$ the original image, $I_{\mathrm{black}}$ its black-image counterpart, and $h=(x,y_{<t})$ the text prefix.
We define the accuracy signal of \method as
\begin{equation}
\Delta_{\mathrm{acc}}(a\mid I,h)
=\log\frac{\pi_0(a\mid I,h)}{\pi_0(a\mid I_{\mathrm{black}},h)}.
\label{eq:accuracy-anchor}
\end{equation}

\Takeaway{\textbf{Visual contrasts provide more reliable accuracy anchors than post-training contrasts.}}

\section{Choosing an Efficiency Anchor}
\label{sec:efficiency}

We next examine the content of reasoning traces to identify opportunities for compression that are specific to VLMs before choosing an efficiency signal.

\begin{table}[t]
\centering
\captionsetup{skip=4pt,justification=raggedright,singlelinecheck=false}
\caption{\textbf{Visual versus text compression.} Accuracy (\%) and mean output tokens (k). The same concise signal shortens visual responses more than text responses while losing less accuracy.}
\label{tab:compression}
\small
\setlength{\tabcolsep}{1pt}
\renewcommand{\arraystretch}{1.18}
\definecolor{effrow}{cmyk}{0.12,0,0,0}
\begin{tabular}{>{\raggedright\arraybackslash}p{\dimexpr.13\columnwidth-2\tabcolsep\relax}*{6}{>{\raggedleft\arraybackslash}p{\dimexpr.145\columnwidth-2\tabcolsep\relax}}}
\toprule
\multirow{3}{*}[-4pt]{Setting} & \multicolumn{2}{c}{Visual} & \multicolumn{4}{c}{Text-only} \\
\cmidrule(lr){2-3}\cmidrule(lr){4-7}
& \multicolumn{2}{c}{MathVision} & \multicolumn{2}{c}{AIME25~\cite{NEURIPS2025_1d27c01e}} & \multicolumn{2}{c}{HMMT25~\cite{NEURIPS2025_1d27c01e}} \\
\cmidrule(lr){2-3}\cmidrule(lr){4-5}\cmidrule(lr){6-7}
& Acc.$\uparrow$ & Tokens$\downarrow$ & Acc.$\uparrow$ & Tokens$\downarrow$ & Acc.$\uparrow$ & Tokens$\downarrow$ \\
\midrule
\multicolumn{7}{l}{\textit{Qwen3-VL-4B-Thinking}} \\
\addlinespace[2pt]
Base & 62.17 & 15.1 & 61.04 & 28.2 & 42.81 & 32.8 \\
\rowcolor{effrow}
Trained & 61.58 & 8.0 & 57.50 & 23.4 & 41.46 & 27.1 \\
\midrule
\multicolumn{7}{l}{\textit{Qwen3.5-4B}} \\
\addlinespace[2pt]
Base & 73.22 & 14.7 & 66.98 & 26.8 & 57.71 & 30.0 \\
\rowcolor{effrow}
Trained & 72.37 & 11.1 & 50.73 & 29.6 & 47.60 & 31.0 \\
\bottomrule
\end{tabular}
\end{table}

\begin{table*}[t]
\centering
\captionsetup{skip=4pt,justification=raggedright,singlelinecheck=false}
\caption{\textbf{Strongest observed compression by signal source.} MathVision accuracy (\%) and mean output tokens (k) after efficiency-only training. Blue cells mark the same-family 4B source, which compresses the other students more than their own signals.}
\label{tab:source}
\small
\setlength{\tabcolsep}{2pt}
\renewcommand{\arraystretch}{1.18}
\definecolor{effrow}{cmyk}{0.12,0,0,0}
\begin{tabular}{>{\raggedright\arraybackslash}p{\dimexpr.245\textwidth-2\tabcolsep\relax}*{2}{>{\centering\arraybackslash}p{\dimexpr.0725\textwidth-2\tabcolsep\relax}}*{3}{>{\centering\arraybackslash}p{\dimexpr.099333333\textwidth-2\tabcolsep\relax}>{\centering\arraybackslash}p{\dimexpr.104\textwidth-2\tabcolsep\relax}}}
\toprule
\multicolumn{1}{c}{\multirow{2}{*}[-2pt]{Student}} & \multicolumn{2}{c}{Base} & \multicolumn{2}{c}{Own signal} & \multicolumn{2}{c}{\parbox[c]{\dimexpr.203333333\textwidth-2\tabcolsep\relax}{\centering Qwen3-VL-4B-Thinking}} & \multicolumn{2}{c}{Qwen3.5-4B} \\
\cmidrule(lr){2-3}\cmidrule(lr){4-5}\cmidrule(lr){6-7}\cmidrule(lr){8-9}
& Acc.$\uparrow$ & Tokens$\downarrow$ & Acc.$\uparrow$ & Tokens$\downarrow$ & Acc.$\uparrow$ & Tokens$\downarrow$ & Acc.$\uparrow$ & Tokens$\downarrow$ \\
\midrule
Qwen3-VL-2B-Thinking & 46.94 & 17.7 & \textbf{46.55} & \textbf{13.7} & \cellcolor{effrow}\textbf{43.42} & \cellcolor{effrow}\textbf{9.0} & \textbf{46.58} & \textbf{16.8} \\
Qwen3-VL-4B-Thinking & 62.17 & 15.1 & \textbf{61.58} & \textbf{8.0} & \cellcolor{effrow}\textbf{61.58} & \cellcolor{effrow}\textbf{8.0} & \textbf{61.28} & \textbf{15.1} \\
Qwen3-VL-8B-Thinking & 64.24 & 14.0 & \textbf{64.05} & \textbf{8.6} & \cellcolor{effrow}\textbf{62.27} & \cellcolor{effrow}\textbf{6.1} & \textbf{63.59} & \textbf{14.1} \\
\midrule
Qwen3.5-2B & 44.47 & 23.9 & \textbf{44.80} & \textbf{23.5} & \textbf{45.03} & \textbf{23.3} & \cellcolor{effrow}\textbf{42.07} & \cellcolor{effrow}\textbf{20.6} \\
Qwen3.5-4B & 73.22 & 14.7 & \textbf{72.37} & \textbf{11.1} & \textbf{72.60} & \textbf{13.7} & \cellcolor{effrow}\textbf{72.37} & \cellcolor{effrow}\textbf{11.1} \\
Qwen3.5-9B & 78.49 & 13.6 & \textbf{77.96} & \textbf{13.3} & \textbf{77.14} & \textbf{12.1} & \cellcolor{effrow}\textbf{77.73} & \cellcolor{effrow}\textbf{10.9} \\
\bottomrule
\end{tabular}
\end{table*}

\subsection{Identifying compressible reasoning}
\label{sec:eff-traces}

\begin{figure}[t]
\centering
\includegraphics[width=\columnwidth]{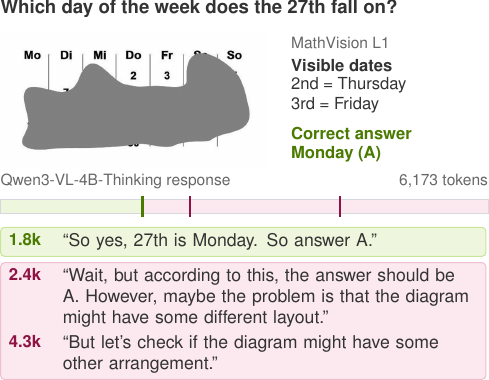}
\caption{\textbf{Visual rechecking after the answer is known.} On a MathVision L1 calendar problem~\cite{NEURIPS2024_ad0edc7d}, Qwen3-VL-4B-Thinking reaches the correct answer and then rechecks the same layout. Markers on the bar show where each excerpt occurs in the response. Most of the response follows the correct answer.}
\label{fig:visual-rechecking}
\end{figure}

We continue the diagnosis on MathVision with the same two students.
Even on L1, the easiest level, both students generate more than 10k tokens per response on average.

\looseness=-1
\Cref{fig:visual-rechecking} shows how visual confirmation can continue after the problem is solved.
Qwen3-VL-4B-Thinking reaches the correct answer early, then questions whether the calendar has a different layout and checks the same layout again, adding thousands of tokens without changing the answer.
This example illustrates low-value confirmation of visual information that has already supported the solution.
Such rechecking suggests that visual uncertainty can lengthen a trace even when the mathematical task is simple.
We therefore hypothesize that visual reasoning admits larger token reductions than text-only reasoning while retaining accuracy, and test this next with the same concise-distillation recipe in both domains.

\subsection{Visual reasoning is more compressible}
\label{sec:eff-compress}
\label{sec:eff-source}

We test whether visual reasoning can be compressed more than text-only reasoning while retaining accuracy, as suggested by \cref{sec:eff-traces}.
For this comparison, we use a simple existing signal, the difference between a frozen model's token log-probabilities with and without a concise instruction~\cite{sang2026crispcompressedreasoningiterative}.
For each student, we apply this signal separately to visual and text training data with the same coefficient and update budget.

\begin{figure}[!t]
\centering
\includegraphics[width=\columnwidth]{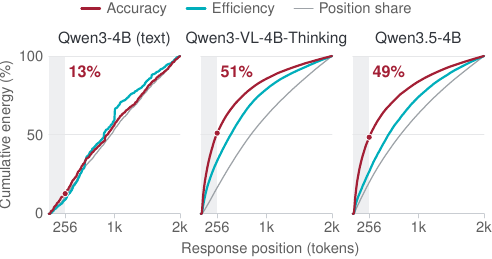}
\caption{\textbf{Visual accuracy signals concentrate early.} Cumulative signal energy over the first 2{,}048 response tokens. Gray curves show the cumulative share of eligible positions. Shading marks the first 256 tokens, with accuracy energy shares labeled. In both visual recipes, the accuracy signal accumulates faster than the efficiency signal, unlike in the text recipe.}
\label{fig:composition}
\end{figure}

\begin{figure*}[!t]
\centering
\includegraphics[width=0.95\textwidth]{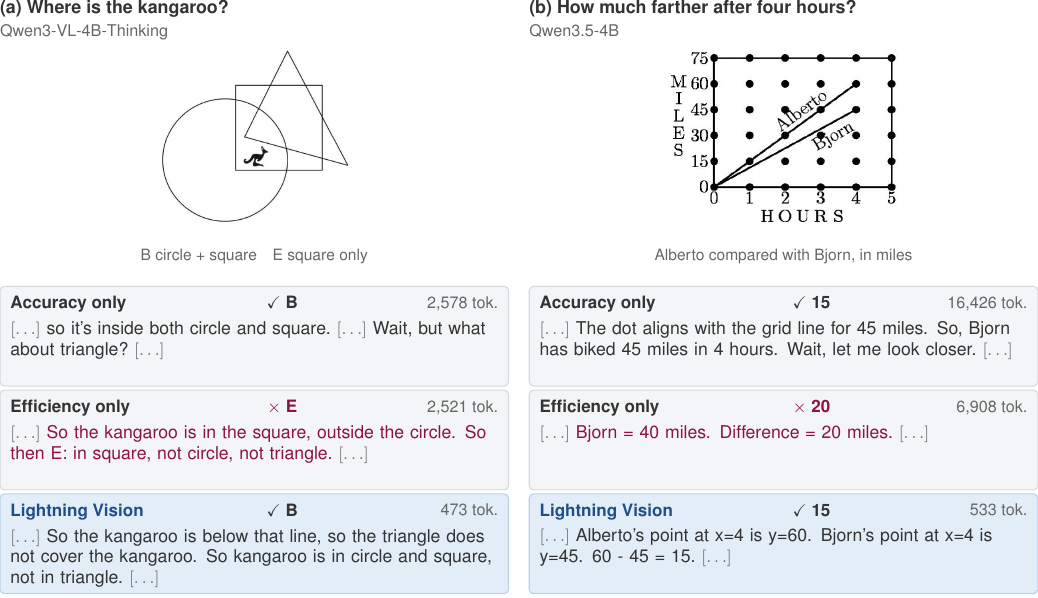}
\caption{\textbf{Joint training combines correct answers with shorter responses.} Spatial containment and chart reading on MathVision compare accuracy-only, efficiency-only, and joint training for Qwen3-VL-4B-Thinking and Qwen3.5-4B. Joint training answers correctly with far fewer tokens than accuracy-only training, whereas efficiency-only training answers incorrectly.}
\label{fig:qualitative}
\end{figure*}

\paragraph{Visual versus text reasoning.}
\Cref{tab:compression} shows that, on both students, the same concise signal shortens visual responses more than text responses while losing less accuracy, and Qwen3.5-4B's text responses even become longer.
These results show that visual reasoning has greater compression potential than text-only reasoning.

\Takeaway{\textbf{OPD training unlocks greater compression potential in visual reasoning than in text-only reasoning.}}

\paragraph{Final efficiency anchor.}
\Cref{tab:source} compares each student's own concise signal with signals from Qwen3-VL-4B-Thinking and Qwen3.5-4B across six students.
A concise signal can transfer within the family and produce stronger compression than the student's own signal.
We therefore use the concise pair from Qwen3-VL-4B-Thinking for the Qwen3-VL students and the pair from Qwen3.5-4B for the Qwen3.5 students.
Let $\pi_c$ denote the frozen same-family 4B model and $h_{\mathrm{short}}$ the prefix with a concise instruction added to the question.
We define the efficiency signal of \method as
\begin{equation}
\Delta_{\mathrm{eff}}(a\mid I,h)
=\log\frac{\pi_c(a\mid I,h_{\mathrm{short}})}{\pi_c(a\mid I,h)}.
\label{eq:efficiency-anchor}
\end{equation}
We next combine these shared efficiency signals with each student's visual accuracy anchor.

\Takeaway{\textbf{Concise signals transfer within a model family, and another model can provide stronger compression than the student's own signal.}}

\section{Combining Accuracy and Efficiency}
\label{sec:composition}
\label{sec:results}

We combine the accuracy and efficiency anchors into \method, then evaluate joint training against single-objective controls and public baselines.

\paragraph{Joint training.}
Following Lightning Weave~\cite{wu2026lightningweaveimprovingaccuracyefficiency}, \method combines the log-ratios in \cref{eq:accuracy-anchor,eq:efficiency-anchor} into a single distillation target
\begin{equation}
q_\lambda(a\mid I,h)
\propto\pi_0(a\mid I,h)
\exp\!\bigl(\Delta_{\mathrm{acc}}+\lambda\Delta_{\mathrm{eff}}\bigr).
\label{eq:combined-target}
\end{equation}
The target reweights the frozen base model's next-token distribution toward tokens that the image supports and toward tokens that the concise instruction favors, and $\lambda$ controls the compression strength.
We train the student toward this target using offline OPD.
Training details and signal measurements are provided in the supplementary material.

\begin{table}[!t]
\centering
\captionsetup{skip=4pt,justification=raggedright,singlelinecheck=false}
\caption{\textbf{Joint training retains both benefits.} MathVision accuracy (\%) and mean output tokens (k). Joint training keeps the accuracy of accuracy-only training at nearly the length of efficiency-only training.}
\label{tab:composition}
\small
\setlength{\tabcolsep}{2.5pt}
\renewcommand{\arraystretch}{1.05}
\definecolor{comprow}{cmyk}{0.12,0,0,0}
\begin{tabular}{@{}>{\raggedright\arraybackslash}p{58pt}*{2}{>{\centering\arraybackslash}p{43pt}}*{2}{>{\centering\arraybackslash}p{30pt}}@{}}
\toprule
& \multicolumn{2}{c}{Qwen3-VL-4B-Thinking} & \multicolumn{2}{c}{Qwen3.5-4B} \\
\cmidrule(lr){2-3}\cmidrule(l){4-5}
Training signal & Acc.$\uparrow$ & Tokens$\downarrow$ & Acc.$\uparrow$ & Tokens$\downarrow$ \\
\midrule
\rowcolor{black!5}
Base & 62.17 & 15.1 & 73.22 & 14.7 \\
Accuracy only & 63.36 & 17.6 & 75.76 & 15.3 \\
Efficiency only & 62.14 & 10.6 & 72.37 & 11.1 \\
\rowcolor{comprow}
\textbf{Combined} & \textbf{64.14} & \textbf{11.8} & \textbf{75.69} & \textbf{11.7} \\
\bottomrule
\end{tabular}
\end{table}

\begin{table*}[!t]
\centering
\captionsetup{skip=4pt,justification=raggedright,singlelinecheck=false}
\caption{\textbf{Main results across six reasoning VLMs.} Accuracy (Acc., \%) and mean output tokens (Tok., k) are paired for each benchmark, and Base denotes the starting checkpoint. \method improves the average accuracy and shortens responses for every student, with a mean gain of 1.54 percentage points and 21.2\% fewer tokens. Compared with other post-training methods, it achieves state-of-the-art trade-offs between accuracy and response length.}
\label{tab:main}
\label{tab:external}
\small
\setlength{\tabcolsep}{2pt}
\renewcommand{\arraystretch}{1.08}
\definecolor{mainrow}{cmyk}{0.12,0,0,0}
\begin{tabular}{>{\raggedright\arraybackslash}p{\dimexpr.24\textwidth-2\tabcolsep\relax}*{12}{>{\centering\arraybackslash}p{\dimexpr.063333333\textwidth-2\tabcolsep\relax}}}
\toprule
\multirow{2}{*}{Method} & \multicolumn{2}{c}{We-Math} & \multicolumn{2}{c}{MMMU} & \multicolumn{2}{c}{LogicVista} & \multicolumn{2}{c}{MathVista} & \multicolumn{2}{c}{MathVision} & \multicolumn{2}{c}{Average} \\
\cmidrule(lr){2-3}\cmidrule(lr){4-5}\cmidrule(lr){6-7}\cmidrule(lr){8-9}\cmidrule(lr){10-11}\cmidrule(lr){12-13}
& Acc.$\uparrow$ & Tok.$\downarrow$ & Acc.$\uparrow$ & Tok.$\downarrow$ & Acc.$\uparrow$ & Tok.$\downarrow$ & Acc.$\uparrow$ & Tok.$\downarrow$ & Acc.$\uparrow$ & Tok.$\downarrow$ & Acc.$\uparrow$ & Tok.$\downarrow$ \\
\midrule
\multicolumn{13}{l}{\textit{Qwen3-VL-2B-Thinking}} \\
Base & 52.17 & 8.00 & \textbf{59.44} & 9.09 & 54.96 & 8.98 & 71.40 & 3.98 & 46.94 & 17.65 & 56.98 & 9.54 \\
VIG~\cite{luo-etal-2026-vig} & 55.62 & \textbf{5.67} & 58.33 & \textbf{7.22} & 51.45 & \textbf{6.73} & 72.20 & \textbf{2.53} & \textbf{47.96} & \textbf{15.15} & 57.11 & \textbf{7.46} \\
VCSD (offline)~\cite{liang2026visualcontrastiveselfdistillation} & 55.62 & 8.35 & 57.33 & 11.50 & 52.50 & 12.81 & 71.15 & 4.49 & 47.14 & 20.59 & 56.75 & 11.55 \\
\rowcolor{mainrow}
\textbf{\method} & \textbf{56.90} & 5.80 & 57.78 & 8.35 & \textbf{55.70} & 8.43 & \textbf{73.05} & 2.94 & 47.89 & 16.54 & \textbf{58.27} & 8.41 \\
\midrule
\multicolumn{13}{l}{\textit{Qwen3-VL-4B-Thinking}} \\
Base & 66.86 & 5.87 & 69.22 & 7.27 & 62.79 & 7.52 & 76.30 & 3.79 & 62.17 & 15.14 & 67.47 & 7.92 \\
VIG~\cite{luo-etal-2026-vig} & 66.86 & 3.67 & \textbf{70.67} & \textbf{5.00} & 65.55 & \textbf{4.88} & 79.40 & \textbf{1.95} & 62.96 & 12.42 & 69.09 & \textbf{5.58} \\
VCSD (offline)~\cite{liang2026visualcontrastiveselfdistillation} & \textbf{68.15} & 5.77 & 70.56 & 7.52 & \textbf{66.29} & 8.34 & 78.80 & 3.73 & 63.03 & 16.59 & \textbf{69.36} & 8.39 \\
\rowcolor{mainrow}
\textbf{\method} & 67.55 & \textbf{3.50} & 70.22 & 5.24 & 64.21 & 5.64 & \textbf{79.45} & 2.00 & \textbf{64.14} & \textbf{11.77} & 69.12 & 5.63 \\
\midrule
\multicolumn{13}{l}{\textit{Qwen3-VL-8B-Thinking}} \\
Base & 65.88 & 4.08 & 72.11 & 5.65 & 64.95 & 6.01 & 79.90 & 2.31 & 64.24 & 14.01 & 69.42 & 6.41 \\
VIG~\cite{luo-etal-2026-vig} & \textbf{71.99} & 3.22 & 72.22 & \textbf{4.59} & 63.09 & \textbf{4.64} & \textbf{81.15} & \textbf{1.69} & 65.07 & 12.04 & 70.70 & \textbf{5.24} \\
BiPS~\cite{Zhang_2026_CVPR} & 66.96 & 3.93 & 72.78 & 5.68 & 64.88 & 7.28 & 79.35 & 2.53 & 65.95 & 14.18 & 69.98 & 6.72 \\
VCSD (offline)~\cite{liang2026visualcontrastiveselfdistillation} & 70.22 & 4.12 & \textbf{73.00} & 5.73 & \textbf{67.64} & 6.36 & 79.85 & 2.24 & 65.76 & 15.10 & 71.29 & 6.71 \\
\rowcolor{mainrow}
\textbf{\method} & 70.02 & \textbf{3.03} & \textbf{73.00} & 4.88 & 66.82 & 5.15 & 80.40 & 1.91 & \textbf{66.35} & \textbf{11.65} & \textbf{71.32} & 5.32 \\
\midrule
\multicolumn{13}{l}{\textit{Qwen3.5-2B}} \\
Base & 60.95 & 12.58 & 57.33 & 13.37 & 53.54 & 14.53 & 75.70 & 7.09 & 44.47 & 23.90 & 58.40 & 14.29 \\
VCSD (offline)~\cite{liang2026visualcontrastiveselfdistillation} & 58.28 & 13.26 & 54.67 & 15.18 & 52.27 & 16.77 & 75.75 & 7.61 & 41.02 & 26.64 & 56.40 & 15.89 \\
\rowcolor{mainrow}
\textbf{\method} & \textbf{63.71} & \textbf{9.58} & \textbf{62.00} & \textbf{11.08} & \textbf{54.14} & \textbf{11.40} & \textbf{76.90} & \textbf{4.79} & \textbf{47.57} & \textbf{21.58} & \textbf{60.86} & \textbf{11.69} \\
\midrule
\multicolumn{13}{l}{\textit{Qwen3.5-4B}} \\
Base & 80.57 & 7.72 & 74.78 & 7.68 & 72.11 & 9.38 & 83.60 & 4.44 & 73.22 & 14.72 & 76.86 & 8.79 \\
Vision-OPD~\cite{yuan2026visionopdlearningfinedetails} & 76.53 & 8.48 & 73.56 & 7.99 & 70.77 & 9.78 & 80.95 & 5.17 & 71.94 & 15.82 & 74.75 & 9.45 \\
S$^2$VOPD~\cite{li2026selfsupervisedvisualonpolicydistillation} & 81.07 & 8.17 & 76.56 & 8.06 & 70.77 & 9.71 & 82.55 & 4.90 & 72.60 & 15.31 & 76.71 & 9.23 \\
OPD-Aha~\cite{qiu2026opdahalinguisticmomentumvisual} & 78.40 & 8.59 & 72.33 & 8.12 & 69.35 & 9.24 & 82.75 & 5.11 & 70.36 & 16.59 & 74.64 & 9.53 \\
VCSD (offline)~\cite{liang2026visualcontrastiveselfdistillation} & \textbf{82.45} & 7.32 & \textbf{77.11} & 7.49 & 73.38 & 9.32 & 84.60 & 4.00 & 75.16 & 15.27 & \textbf{78.54} & 8.68 \\
\rowcolor{mainrow}
\textbf{\method} & 80.18 & \textbf{5.12} & 74.33 & \textbf{5.69} & \textbf{74.12} & \textbf{6.56} & \textbf{85.65} & \textbf{2.78} & \textbf{75.69} & \textbf{11.73} & 78.00 & \textbf{6.37} \\
\midrule
\multicolumn{13}{l}{\textit{Qwen3.5-9B}} \\
Base & 83.23 & 6.67 & \textbf{78.89} & 6.99 & 75.39 & 8.69 & 85.35 & 4.01 & 78.49 & 13.64 & 80.27 & 8.00 \\
Vision-OPD~\cite{yuan2026visionopdlearningfinedetails} & 82.94 & 7.37 & 75.67 & 7.34 & 77.26 & 9.08 & 84.75 & 4.63 & 78.91 & 14.40 & 79.91 & 8.57 \\
S$^2$VOPD~\cite{li2026selfsupervisedvisualonpolicydistillation} & 82.74 & 7.05 & 77.22 & 7.30 & 75.17 & 8.98 & 85.25 & 4.36 & 78.78 & 13.88 & 79.83 & 8.31 \\
OPD-Aha~\cite{qiu2026opdahalinguisticmomentumvisual} & 83.04 & 6.33 & 77.00 & 7.09 & \textbf{78.45} & 8.71 & 85.45 & 3.73 & 79.38 & 13.65 & 80.66 & 7.90 \\
VCSD (offline)~\cite{liang2026visualcontrastiveselfdistillation} & \textbf{84.02} & 6.58 & 77.11 & 7.09 & 76.51 & 8.71 & 86.10 & 3.89 & \textbf{80.62} & 13.67 & 80.87 & 7.99 \\
\rowcolor{mainrow}
\textbf{\method} & 83.33 & \textbf{4.40} & 77.56 & \textbf{5.46} & 77.03 & \textbf{6.70} & \textbf{87.20} & \textbf{2.75} & 80.20 & \textbf{11.07} & \textbf{81.06} & \textbf{6.07} \\
\bottomrule
\end{tabular}
\end{table*}

\begin{figure*}[!t]
\centering
\includegraphics[width=\textwidth]{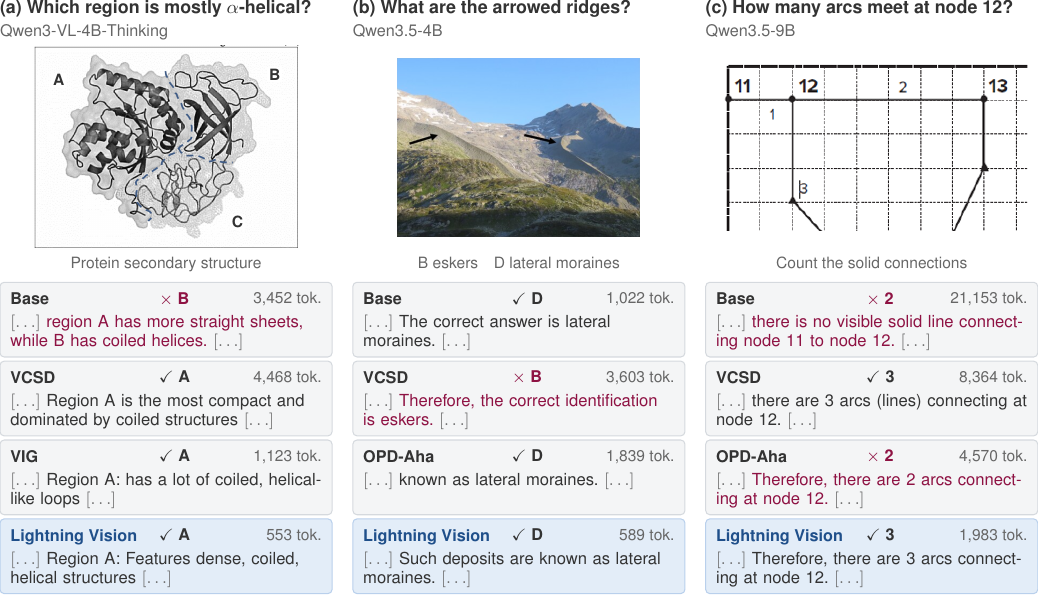}
\caption{\textbf{Correct visual reasoning with shorter responses.} Selected examples compare \method with Base, VCSD, and VIG or OPD-Aha. \method answers correctly in all three cases with fewer tokens than every baseline.}
\label{fig:qualitative-baselines}
\end{figure*}

\paragraph{Benefits of joint training.}
\Cref{tab:composition} shows that joint training matches or exceeds the accuracy of accuracy-only training, improves accuracy over efficiency-only training, and keeps responses nearly as short as those of efficiency-only training.
Accuracy-only training even lengthens responses on both students, and adding the efficiency signal removes this cost.
\Cref{fig:qualitative} presents qualitative examples where jointly trained models answer correctly when efficiency-only models fail and use fewer tokens than accuracy-only models.

\paragraph{Signal profiles.}
\Cref{fig:composition} shows that the visual accuracy signal concentrates in the opening of the trace, where the model reads the image, while the efficiency signal is spread more evenly across it.
In the text recipe, by contrast, the accuracy and efficiency signals are distributed similarly across the trace.

\paragraph{Gains across model sizes.}
The results in \cref{tab:main} show that \method improves the five-benchmark mean accuracy and reduces generated tokens for every student in both model families.
Averaged across the six students, it gains 1.54 percentage points in accuracy while reducing output length by 21.2\% relative to the starting models.
The token savings range from 11.8\% to 28.9\% across students from 2B to 9B.
Qwen3.5-9B, whose concise signal comes from the smaller Qwen3.5-4B, reaches 81.06\% mean accuracy with 24.1\% fewer tokens than its starting model.

\paragraph{Comparison with public baselines.}
\method improves the six-student mean accuracy over VCSD by 0.90 percentage points while reducing output length by 26.3\% on average, and its responses are shorter than those of VCSD for all six students.
On Qwen3-VL-8B-Thinking, \method matches the mean accuracy of VCSD with 5.32k instead of 6.71k tokens and exceeds BiPS by 1.34 points with 20.8\% fewer tokens.
VIG, which targets compression, produces shorter responses on the three Qwen3-VL students, while \method matches or exceeds its mean accuracy on all three.
On both Qwen3.5-4B and Qwen3.5-9B, \method achieves higher mean accuracy and shorter responses than Vision-OPD, S$^2$VOPD, and OPD-Aha.
\Cref{fig:qualitative-baselines} presents qualitative examples in which \method answers correctly while using fewer tokens than all compared baselines.
Across all six students, no compared method is both more accurate and more concise than \method, so it achieves state-of-the-art trade-offs between accuracy and response length.

\Takeaway{\textbf{Joint distillation retains visual accuracy gains while substantially shortening reasoning traces.}}

\section{Conclusion}
\label{sec:conclusion}

We presented a roadmap for improving the accuracy and efficiency of reasoning VLMs through on-policy distillation.
Our study shows that visual contrasts provide effective accuracy anchors, while visual reasoning offers greater compression potential than text-only reasoning.
Concise signals also transfer within a model family, so a smaller model can supply efficiency supervision for larger students.
The accuracy and efficiency signals emphasize different parts of the reasoning trace, and joint training retains their complementary benefits.
These findings lead to \method, which jointly distills the visual accuracy and efficiency signals.
Across six students and five benchmarks, \method improves average accuracy by 1.54 percentage points and reduces generated tokens by 21.2\% relative to the starting models.
Compared with other post-training methods, it achieves state-of-the-art trade-offs between accuracy and response length, and offers a new and effective route to the accuracy-efficiency frontier.

\par\pagebreak
\pdfbookmark[1]{References}{references}
{\small
\bibliographystyle{ieeenat_fullname}
\bibliography{main}

@misc{bai2025qwen3vltechnicalreport,
      title={{Qwen3-VL} Technical Report},
      author={Shuai Bai and Yuxuan Cai and Ruizhe Chen and Keqin Chen and Xionghui Chen and Zesen Cheng and Lianghao Deng and Wei Ding and Chang Gao and Chunjiang Ge and Wenbin Ge and Zhifang Guo and Qidong Huang and Jie Huang and Fei Huang and Binyuan Hui and Shutong Jiang and Zhaohai Li and Mingsheng Li and Mei Li and Kaixin Li and Zicheng Lin and Junyang Lin and Xuejing Liu and Jiawei Liu and Chenglong Liu and Yang Liu and Dayiheng Liu and Shixuan Liu and Dunjie Lu and Ruilin Luo and Chenxu Lv and Rui Men and Lingchen Meng and Xuancheng Ren and Xingzhang Ren and Sibo Song and Yuchong Sun and Jun Tang and Jianhong Tu and Jianqiang Wan and Peng Wang and Pengfei Wang and Qiuyue Wang and Yuxuan Wang and Tianbao Xie and Yiheng Xu and Haiyang Xu and Jin Xu and Zhibo Yang and Mingkun Yang and Jianxin Yang and An Yang and Bowen Yu and Fei Zhang and Hang Zhang and Xi Zhang and Bo Zheng and Humen Zhong and Jingren Zhou and Fan Zhou and Jing Zhou and Yuanzhi Zhu and Ke Zhu},
      year={2025},
      eprint={2511.21631},
      archivePrefix={arXiv},
      primaryClass={cs.CV},
      url={https://arxiv.org/abs/2511.21631},
}

@misc{sarch2026vero,
      title={Vero: An Open {RL} Recipe for General Visual Reasoning}, 
      author={Gabriel Sarch and Linrong Cai and Qunzhong Wang and Haoyang Wu and Danqi Chen and Zhuang Liu},
      year={2026},
      eprint={2604.04917},
      archivePrefix={arXiv},
      primaryClass={cs.CV},
      url={https://arxiv.org/abs/2604.04917}, 
}

@misc{wu2026lightningweaveimprovingaccuracyefficiency,
      title={{Lightning Weave}: Improving the Accuracy-Efficiency Frontier of Reasoning Models through Capability Composition},
      author={Yecheng Wu and Song Han and Han Cai},
      year={2026},
      eprint={2609.14708},
      archivePrefix={arXiv},
      primaryClass={cs.AI},
      url={https://arxiv.org/abs/2609.14708},
}

@misc{liang2026visualcontrastiveselfdistillation,
      title={Visual Contrastive Self-Distillation},
      author={Yijun Liang and Yunjie Tian and Yijiang Li and Yuqi Jia and Kaishen Wang and Tianyi Zhou and Di Fu},
      year={2026},
      eprint={2607.21556},
      archivePrefix={arXiv},
      primaryClass={cs.CV},
      url={https://arxiv.org/abs/2607.21556},
}

@misc{lin2026mmfinereasonclosingmultimodalreasoning,
      title={{MMFineReason}: Closing the Multimodal Reasoning Gap via Open Data-Centric Methods},
      author={Honglin Lin and Zheng Liu and Yun Zhu and Chonghan Qin and Juekai Lin and Xiaoran Shang and Conghui He and Wentao Zhang and Lijun Wu},
      year={2026},
      eprint={2601.21821},
      archivePrefix={arXiv},
      primaryClass={cs.CV},
      url={https://arxiv.org/abs/2601.21821},
}

@misc{sang2026crispcompressedreasoningiterative,
      title={{CRISP}: Compressed Reasoning via Iterative Self-Policy Distillation},
      author={Hejian Sang and Yuanda Xu and Zhengze Zhou and Ran He and Zhipeng Wang and Jiachen Sun},
      year={2026},
      eprint={2603.05433},
      archivePrefix={arXiv},
      primaryClass={cs.LG},
      url={https://arxiv.org/abs/2603.05433},
}

@inproceedings{ICLR2024_5be69a58,
 author = {Agarwal, Rishabh and Vieillard, Nino and Zhou, Yongchao and Stanczyk, Piotr and Ramos Garea, Sabela and Geist, Matthieu and Bachem, Olivier},
 booktitle = {International Conference on Learning Representations},
 editor = {B. Kim and Y. Yue and S. Chaudhuri and K. Fragkiadaki and M. Khan and Y. Sun},
 pages = {21246--21263},
 title = {On-Policy Distillation of Language Models: Learning from Self-Generated Mistakes},
 url = {https://proceedings.iclr.cc/paper_files/paper/2024/file/5be69a584901a26c521c2b51e40a4c20-Paper-Conference.pdf},
 volume = {2024},
 year = {2024}
}

@inproceedings{ICLR2024_8ac015d4,
 author = {Gu, Yuxian and Dong, Li and Wei, Furu and Huang, Minlie},
 booktitle = {International Conference on Learning Representations},
 editor = {B. Kim and Y. Yue and S. Chaudhuri and K. Fragkiadaki and M. Khan and Y. Sun},
 pages = {32694--32717},
 title = {{MiniLLM}: Knowledge Distillation of Large Language Models},
 url = {https://proceedings.iclr.cc/paper_files/paper/2024/file/8ac015d409635f196f9e3e9dcfb9a94e-Paper-Conference.pdf},
 volume = {2024},
 year = {2024}
}

@InProceedings{pmlr-v235-ko24c,
  title = 	 {{D}isti{LLM}: Towards Streamlined Distillation for Large Language Models},
  author =       {Ko, Jongwoo and Kim, Sungnyun and Chen, Tianyi and Yun, Se-Young},
  booktitle = 	 {Proceedings of the 41st International Conference on Machine Learning},
  pages = 	 {24872--24895},
  year = 	 {2024},
  editor = 	 {Salakhutdinov, Ruslan and Kolter, Zico and Heller, Katherine and Weller, Adrian and Oliver, Nuria and Scarlett, Jonathan and Berkenkamp, Felix},
  volume = 	 {235},
  series = 	 {Proceedings of Machine Learning Research},
  month = 	 {21--27 Jul},
  publisher =    {PMLR},
  url = 	 {https://proceedings.mlr.press/v235/ko24c.html}
}

@InProceedings{pmlr-v306-yoon26f,
  title = 	 {Decomposed On-Policy Distillation for Vision-Language Reasoning: Steering Gradients for Visual Grounding},
  author =       {Yoon, Hee Suk and Yoon, Eunseop and Jang, Jaehyun and Eom, Soohwan and Hong, Ji Woo and Hasegawa-Johnson, Mark A. and Dai, Qi and Luo, Chong and Yoo, Chang D.},
  booktitle = 	 {Proceedings of the 43rd International Conference on Machine Learning},
  pages = 	 {149714--149737},
  year = 	 {2026},
  editor = 	 {Zhang, Tong and Dudik, Miroslav and Jaggi, Martin and Agarwal, Alekh and Li, Sharon and Schuurmans, Dale and Zhu, Jerry and Berkenkamp, Felix and Dong, Hanze and Bietti, Alberto},
  volume = 	 {306},
  series = 	 {Proceedings of Machine Learning Research},
  month = 	 {06--11 Jul},
  publisher =    {PMLR},
  url = 	 {https://proceedings.mlr.press/v306/yoon26f.html}
}

@InProceedings{Zhang_2026_CVPR,
    author    = {Zhang, Shuoshuo and Zhang, Yizhen and Fu, Jingjing and Song, Lei and Bian, Jiang and Yang, Yujiu and Wang, Rui},
    title     = {See Less, See Right: Bi-directional Perceptual Shaping For Multimodal Reasoning},
    booktitle = {Proceedings of the IEEE/CVF Conference on Computer Vision and Pattern Recognition (CVPR)},
    month     = {June},
    year      = {2026},
    pages     = {33499-33509}
}

@inproceedings{luo-etal-2026-vig,
    title = "{VIG}: Visual Information Gain as a Reward Signal for Multimodal Chain-of-Thought Compression",
    author = "Luo, Wen  and
      Yi, Xiaohan  and
      Huang, Xiaotao  and
      Huang, Liqun",
    editor = "Lee, Hung-Yi  and
      Dev, Sunipa  and
      Li, Jessy  and
      Elliott, Desmond",
    booktitle = "Findings of the {A}ssociation for {C}omputational {L}inguistics: {EMNLP} 2026",
    month = oct,
    year = "2026",
    address = "Budapest, Hungary",
    publisher = "Association for Computational Linguistics",
    url = "https://aclanthology.org/2026.findings-emnlp.219/",
    doi = "10.18653/2026.findings-emnlp.219",
    pages = "4574--4593",
    ISBN = "979-8-89176-462-0"
}

@misc{fu2026rethinkingonpolicydistillationlarge,
      title={Rethinking On-Policy Distillation of Large Language Models {II}: One Training Example},
      author={Zixuan Fu and Bingxiang He and Yuxin Zuo and Haohuan Huang and Jinqian Zhang and Ruhang Xiao and Cheng Qian and Qinyu Luo and Huan-ang Gao and Yudong Wang and Zhiyuan Liu and Ning Ding and Chaojun Xiao},
      year={2026},
      eprint={2609.04172},
      archivePrefix={arXiv},
      primaryClass={cs.AI},
      url={https://arxiv.org/abs/2609.04172},
}

@misc{li2026selfsupervisedvisualonpolicydistillation,
      title={Self-Supervised Visual On-Policy Distillation},
      author={Yijiang Li and Yijun Liang and Yunjie Tian and Bingyang Wang and Ke Zhang and Zhenfei Yin and Di Fu and Philip Torr and Nuno Vasconcelos},
      year={2026},
      eprint={2608.14144},
      archivePrefix={arXiv},
      primaryClass={cs.CV},
      url={https://arxiv.org/abs/2608.14144},
}

@misc{ruan2026contrastiveonpolicydistillation,
      title={Contrastive On-Policy Distillation},
      author={Jiacheng Ruan and Jun Tang and Wenzhen Yuan and Ting Liu and Shuai Bai and Dayiheng Liu and Zhibo Yang and Yuzhuo Fu},
      year={2026},
      eprint={2607.19046},
      archivePrefix={arXiv},
      primaryClass={cs.CV},
      url={https://arxiv.org/abs/2607.19046},
}

@misc{yuan2026visionopdlearningfinedetails,
      title={{Vision-OPD}: Learning to See Fine Details for Multimodal {LLMs} via On-Policy Self-Distillation},
      author={Qianhao Yuan and Jie Lou and Xing Yu and Hongyu Lin and Le Sun and Xianpei Han and Yaojie Lu},
      year={2026},
      eprint={2605.18740},
      archivePrefix={arXiv},
      primaryClass={cs.CV},
      url={https://arxiv.org/abs/2605.18740},
}

@misc{hinton2015distillingknowledgeneuralnetwork,
      title={Distilling the Knowledge in a Neural Network},
      author={Geoffrey Hinton and Oriol Vinyals and Jeff Dean},
      year={2015},
      eprint={1503.02531},
      archivePrefix={arXiv},
      primaryClass={stat.ML},
      url={https://arxiv.org/abs/1503.02531},
}

@misc{feng2026weaktostronggeneralizationdirectonpolicy,
      title={Weak-to-Strong Generalization via Direct On-Policy Distillation},
      author={Shiyuan Feng and Huan-ang Gao and Haohan Chi and Hanlin Wu and Zhilong Zhang and Zheng Jiang and Bingxiang He and Wei-Ying Ma and Ya-Qin Zhang and Hao Zhou},
      year={2026},
      eprint={2607.05394},
      archivePrefix={arXiv},
      primaryClass={cs.LG},
      url={https://arxiv.org/abs/2607.05394},
}

@misc{li2026rethinkingonpolicydistillationlarge,
      title={Rethinking On-Policy Distillation of Large Language Models: Phenomenology, Mechanism, and Recipe},
      author={Yaxuan Li and Yuxin Zuo and Bingxiang He and Jinqian Zhang and Chaojun Xiao and Cheng Qian and Tianyu Yu and Huan-ang Gao and Wenkai Yang and Zhiyuan Liu and Ning Ding},
      year={2026},
      eprint={2604.13016},
      archivePrefix={arXiv},
      primaryClass={cs.LG},
      url={https://arxiv.org/abs/2604.13016},
}

@misc{armandpour2026unmaskingonpolicydistillationhelps,
      title={Unmasking On-Policy Distillation: Where It Helps, Where It Hurts, and Why},
      author={Mohammadreza Armandpour and Fatih Ilhan and David Harrison and Ajay Jaiswal and Duc N. M Hoang and Fartash Faghri and Yizhe Zhang and Minsik Cho and Mehrdad Farajtabar},
      year={2026},
      eprint={2605.10889},
      archivePrefix={arXiv},
      primaryClass={cs.LG},
      url={https://arxiv.org/abs/2605.10889},
}

@misc{pei2026negativeselfdistillationlearningreason,
      title={Negative Self-Distillation: Learning to Reason by Avoiding Flaws},
      author={Rongcan Pei and Zhepei Wei and Shuyao Xu and Xinyu Zhu and Wei-Lin Chen and Yu Meng},
      year={2026},
      eprint={2609.11699},
      archivePrefix={arXiv},
      primaryClass={cs.CL},
      url={https://arxiv.org/abs/2609.11699},
}

@misc{ma2026mopdmultiteacheronpolicydistillation,
      title={{MOPD}: Multi-Teacher On-Policy Distillation for Capability Integration in {LLM} Post-Training},
      author={Wenhan Ma and Jianyu Wei and Liang Zhao and Hailin Zhang and Bangjun Xiao and Lei Li and Qibin Yang and Bofei Gao and Yudong Wang and Rang Li and Jinhao Dong and Zhifang Sui and Fuli Luo},
      year={2026},
      eprint={2606.30406},
      archivePrefix={arXiv},
      primaryClass={cs.CL},
      url={https://arxiv.org/abs/2606.30406},
}

@misc{gao2026openmopddiagnosingfixingcapability,
      title={{Open-MOPD}: Diagnosing and Fixing Capability Imbalance in Multi-Teacher On-Policy Distillation},
      author={Huan-ang Gao and Haohan Chi and Yong Yan and Shiyuan Feng and Hanlin Wu and Zheng Jiang and Bingxiang He and Wei-Ying Ma and Ya-Qin Zhang and Hao Zhou},
      year={2026},
      eprint={2608.19098},
      archivePrefix={arXiv},
      primaryClass={cs.LG},
      url={https://arxiv.org/abs/2608.19098},
}

@misc{wu2026lightningopdefficientposttraining,
      title={{Lightning OPD}: Efficient Post-Training for Large Reasoning Models with Offline On-Policy Distillation},
      author={Yecheng Wu and Song Han and Han Cai},
      year={2026},
      eprint={2604.13010},
      archivePrefix={arXiv},
      primaryClass={cs.LG},
      url={https://arxiv.org/abs/2604.13010},
}

@misc{wu2026lightningopd20mitigating,
      title={{Lightning OPD} 2.0: Mitigating Style Bias in Cross-Teacher On-Policy Distillation for Large Reasoning Models},
      author={Yecheng Wu and Song Han and Han Cai},
      year={2026},
      eprint={2607.28449},
      archivePrefix={arXiv},
      primaryClass={cs.CL},
      url={https://arxiv.org/abs/2607.28449},
}

@inproceedings{kim-rush-2016-sequence,
    title = "Sequence-Level Knowledge Distillation",
    author = "Kim, Yoon  and
      Rush, Alexander M.",
    editor = "Su, Jian  and
      Duh, Kevin  and
      Carreras, Xavier",
    booktitle = "Proceedings of the 2016 Conference on Empirical Methods in Natural Language Processing",
    month = nov,
    year = "2016",
    address = "Austin, Texas",
    publisher = "Association for Computational Linguistics",
    url = "https://aclanthology.org/D16-1139/",
    doi = "10.18653/v1/D16-1139",
    pages = "1317--1327"
}

@InProceedings{pmlr-v15-ross11a,
  title = 	 {A Reduction of Imitation Learning and Structured Prediction to No-Regret Online Learning},
  author = 	 {Ross, Stephane and Gordon, Geoffrey and Bagnell, Drew},
  booktitle = 	 {Proceedings of the Fourteenth International Conference on Artificial Intelligence and Statistics},
  pages = 	 {627--635},
  year = 	 {2011},
  editor = 	 {Gordon, Geoffrey and Dunson, David and Dudík, Miroslav},
  volume = 	 {15},
  series = 	 {Proceedings of Machine Learning Research},
  address = 	 {Fort Lauderdale, FL, USA},
  month = 	 {11--13 Apr},
  publisher =    {PMLR},
  url = 	 {https://proceedings.mlr.press/v15/ross11a.html},

}

@inproceedings{wen-etal-2023-f,
    title = "f-Divergence Minimization for Sequence-Level Knowledge Distillation",
    author = "Wen, Yuqiao  and
      Li, Zichao  and
      Du, Wenyu  and
      Mou, Lili",
    editor = "Rogers, Anna  and
      Boyd-Graber, Jordan  and
      Okazaki, Naoaki",
    booktitle = "Proceedings of the 61st Annual Meeting of the {A}ssociation for {C}omputational {L}inguistics (Volume 1: Long Papers)",
    month = jul,
    year = "2023",
    address = "Toronto, Canada",
    publisher = "Association for Computational Linguistics",
    url = "https://aclanthology.org/2023.acl-long.605/",
    doi = "10.18653/v1/2023.acl-long.605",
    pages = "10817--10834"
}

@InProceedings{pmlr-v235-burns24b,
  title = 	 {Weak-to-Strong Generalization: Eliciting Strong Capabilities With Weak Supervision},
  author =       {Burns, Collin and Izmailov, Pavel and Kirchner, Jan Hendrik and Baker, Bowen and Gao, Leo and Aschenbrenner, Leopold and Chen, Yining and Ecoffet, Adrien and Joglekar, Manas and Leike, Jan and Sutskever, Ilya and Wu, Jeffrey},
  booktitle = 	 {Proceedings of the 41st International Conference on Machine Learning},
  pages = 	 {4971--5012},
  year = 	 {2024},
  editor = 	 {Salakhutdinov, Ruslan and Kolter, Zico and Heller, Katherine and Weller, Adrian and Oliver, Nuria and Scarlett, Jonathan and Berkenkamp, Felix},
  volume = 	 {235},
  series = 	 {Proceedings of Machine Learning Research},
  month = 	 {21--27 Jul},
  publisher =    {PMLR},
  url = 	 {https://proceedings.mlr.press/v235/burns24b.html},

}

@InProceedings{pmlr-v306-hubotter26a,
  title = 	 {Reinforcement Learning via Self-Distillation},
  author =       {H\"{u}botter, Jonas and L\"{u}beck, Frederike and Behric, Lejs Deen and Baumann, Anton and Bagatella, Marco and Marta, Daniel and Hakimi, Ido and Shenfeld, Idan and Kleine Buening, Thomas and Guestrin, Carlos and Krause, Andreas},
  booktitle = 	 {Proceedings of the 43rd International Conference on Machine Learning},
  pages = 	 {48677--48721},
  year = 	 {2026},
  editor = 	 {Zhang, Tong and Dudik, Miroslav and Jaggi, Martin and Agarwal, Alekh and Li, Sharon and Schuurmans, Dale and Zhu, Jerry and Berkenkamp, Felix and Dong, Hanze and Bietti, Alberto},
  volume = 	 {306},
  series = 	 {Proceedings of Machine Learning Research},
  month = 	 {06--11 Jul},
  publisher =    {PMLR},
  url = 	 {https://proceedings.mlr.press/v306/hubotter26a.html},

}

@InProceedings{pmlr-v306-zhao26be,
  title = 	 {Self-Distilled Reasoner: On-Policy Self-Distillation for Large Language Models},
  author =       {Zhao, Siyan and Xie, Zhihui and Liu, Mengchen and Huang, Jing and Pang, Guan and Chen, Feiyu and Grover, Aditya},
  booktitle = 	 {Proceedings of the 43rd International Conference on Machine Learning},
  pages = 	 {162433--162448},
  year = 	 {2026},
  editor = 	 {Zhang, Tong and Dudik, Miroslav and Jaggi, Martin and Agarwal, Alekh and Li, Sharon and Schuurmans, Dale and Zhu, Jerry and Berkenkamp, Felix and Dong, Hanze and Bietti, Alberto},
  volume = 	 {306},
  series = 	 {Proceedings of Machine Learning Research},
  month = 	 {06--11 Jul},
  publisher =    {PMLR},
  url = 	 {https://proceedings.mlr.press/v306/zhao26be.html},

}

@inproceedings{han-etal-2025-token,
    title = "Token-Budget-Aware {LLM} Reasoning",
    author = "Han, Tingxu  and
      Wang, Zhenting  and
      Fang, Chunrong  and
      Zhao, Shiyu  and
      Ma, Shiqing  and
      Chen, Zhenyu",
    editor = "Che, Wanxiang  and
      Nabende, Joyce  and
      Shutova, Ekaterina  and
      Pilehvar, Mohammad Taher",
    booktitle = "Findings of the {A}ssociation for {C}omputational {L}inguistics: {ACL} 2025",
    month = jul,
    year = "2025",
    address = "Vienna, Austria",
    publisher = "Association for Computational Linguistics",
    url = "https://aclanthology.org/2025.findings-acl.1274/",
    doi = "10.18653/v1/2025.findings-acl.1274",
    pages = "24842--24855",
    ISBN = "979-8-89176-256-5"
}

@inproceedings{
aggarwal2025l,
title={L1: Controlling How Long A Reasoning Model Thinks With Reinforcement Learning},
author={Pranjal Aggarwal and Sean Welleck},
booktitle={Second Conference on Language Modeling},
year={2025},
url={https://openreview.net/forum?id=4jdIxXBNve}
}

@inproceedings{wang-etal-2025-wait,
    title = "Wait, We Don{'}t Need to ``Wait''! Removing Thinking Tokens Improves Reasoning Efficiency",
    author = "Wang, Chenlong  and
      Feng, Yuanning  and
      Chen, Dongping  and
      Chu, Zhaoyang  and
      Krishna, Ranjay  and
      Zhou, Tianyi",
    editor = "Christodoulopoulos, Christos  and
      Chakraborty, Tanmoy  and
      Rose, Carolyn  and
      Peng, Violet",
    booktitle = "Findings of the {A}ssociation for {C}omputational {L}inguistics: {EMNLP} 2025",
    month = nov,
    year = "2025",
    address = "Suzhou, China",
    publisher = "Association for Computational Linguistics",
    url = "https://aclanthology.org/2025.findings-emnlp.394/",
    doi = "10.18653/v1/2025.findings-emnlp.394",
    pages = "7459--7482",
    ISBN = "979-8-89176-335-7"
}

@inproceedings{NEURIPS2023_6dcf277e,
 author = {Liu, Haotian and Li, Chunyuan and Wu, Qingyang and Lee, Yong Jae},
 booktitle = {Advances in Neural Information Processing Systems},
 doi = {10.52202/075280-1516},
 editor = {A. Oh and T. Naumann and A. Globerson and K. Saenko and M. Hardt and S. Levine},
 pages = {34892--34916},
 publisher = {Curran Associates, Inc.},
 title = {Visual Instruction Tuning},
 url = {https://proceedings.neurips.cc/paper_files/paper/2023/file/6dcf277ea32ce3288914faf369fe6de0-Paper-Conference.pdf},
 volume = {36},
 year = {2023}
}

@InProceedings{Liu_2024_CVPR,
    author    = {Liu, Haotian and Li, Chunyuan and Li, Yuheng and Lee, Yong Jae},
    title     = {Improved Baselines with Visual Instruction Tuning},
    booktitle = {Proceedings of the IEEE/CVF Conference on Computer Vision and Pattern Recognition (CVPR)},
    month     = {June},
    year      = {2024},
    pages     = {26296-26306}
}

@InProceedings{pmlr-v202-li23q,
  title = 	 {{BLIP}-2: Bootstrapping Language-Image Pre-training with Frozen Image Encoders and Large Language Models},
  author =       {Li, Junnan and Li, Dongxu and Savarese, Silvio and Hoi, Steven},
  booktitle = 	 {Proceedings of the 40th International Conference on Machine Learning},
  pages = 	 {19730--19742},
  year = 	 {2023},
  editor = 	 {Krause, Andreas and Brunskill, Emma and Cho, Kyunghyun and Engelhardt, Barbara and Sabato, Sivan and Scarlett, Jonathan},
  volume = 	 {202},
  series = 	 {Proceedings of Machine Learning Research},
  month = 	 {23--29 Jul},
  publisher =    {PMLR},
  url = 	 {https://proceedings.mlr.press/v202/li23q.html},

}

@InProceedings{Lin_2024_CVPR,
    author    = {Lin, Ji and Yin, Hongxu and Ping, Wei and Molchanov, Pavlo and Shoeybi, Mohammad and Han, Song},
    title     = {{VILA}: On Pre-training for Visual Language Models},
    booktitle = {Proceedings of the IEEE/CVF Conference on Computer Vision and Pattern Recognition (CVPR)},
    month     = {June},
    year      = {2024},
    pages     = {26689-26699}
}

@InProceedings{Tong_2024_CVPR,
    author    = {Tong, Shengbang and Liu, Zhuang and Zhai, Yuexiang and Ma, Yi and LeCun, Yann and Xie, Saining},
    title     = {Eyes Wide Shut? Exploring the Visual Shortcomings of Multimodal {LLMs}},
    booktitle = {Proceedings of the IEEE/CVF Conference on Computer Vision and Pattern Recognition (CVPR)},
    month     = {June},
    year      = {2024},
    pages     = {9568-9578}
}

@InProceedings{Leng_2024_CVPR,
    author    = {Leng, Sicong and Zhang, Hang and Chen, Guanzheng and Li, Xin and Lu, Shijian and Miao, Chunyan and Bing, Lidong},
    title     = {Mitigating Object Hallucinations in Large Vision-Language Models through Visual Contrastive Decoding},
    booktitle = {Proceedings of the IEEE/CVF Conference on Computer Vision and Pattern Recognition (CVPR)},
    month     = {June},
    year      = {2024},
    pages     = {13872-13882}
}

@inproceedings{NEURIPS2022_9d560961,
 author = {Wei, Jason and Wang, Xuezhi and Schuurmans, Dale and Bosma, Maarten and ichter, brian and Xia, Fei and Chi, Ed and Le, Quoc V and Zhou, Denny},
 booktitle = {Advances in Neural Information Processing Systems},
 doi = {10.52202/068431-1800},
 editor = {S. Koyejo and S. Mohamed and A. Agarwal and D. Belgrave and K. Cho and A. Oh},
 pages = {24824--24837},
 publisher = {Curran Associates, Inc.},
 title = {Chain-of-Thought Prompting Elicits Reasoning in Large Language Models},
 url = {https://proceedings.neurips.cc/paper_files/paper/2022/file/9d5609613524ecf4f15af0f7b31abca4-Paper-Conference.pdf},
 volume = {35},
 year = {2022}
}

@inproceedings{NEURIPS2025_2b0c4fc1,
 author = {Yao, Huanjin and Huang, Jiaxing and Wu, Wenhao and Zhang, Jingyi and Wang, Yibo and Liu, Shunyu and Wang, Yingjie and Song, YuXin and Feng, Haocheng and Shen, Li and Tao, Dacheng},
 booktitle = {Advances in Neural Information Processing Systems},
 doi = {10.52202/085713-1004},
 editor = {D. Belgrave and C. Zhang and H. Lin and R. Pascanu and P. Koniusz and M. Ghassemi and N. Chen},
 pages = {29918--29952},
 publisher = {Curran Associates, Inc.},
 title = {Mulberry: Empowering {MLLM} with o1-like Reasoning and Reflection via Collective Monte Carlo Tree Search},
 url = {https://proceedings.neurips.cc/paper_files/paper/2025/file/2b0c4fc1bd52329279c51ad2ddec9ace-Paper-Conference.pdf},
 volume = {38, Main Conference},
 year = {2025}
}

@inproceedings{NEURIPS2024_fb820110,
 author = {Hu, Yushi and Shi, Weijia and Fu, Xingyu and Roth, Dan and Ostendorf, Mari and Zettlemoyer, Luke and Smith, Noah and Krishna, Ranjay},
 booktitle = {Advances in Neural Information Processing Systems},
 doi = {10.52202/079017-4423},
 editor = {A. Globerson and L. Mackey and D. Belgrave and A. Fan and U. Paquet and J. Tomczak and C. Zhang},
 pages = {139348--139379},
 publisher = {Curran Associates, Inc.},
 title = {Visual Sketchpad: Sketching as a Visual Chain of Thought for Multimodal Language Models},
 url = {https://proceedings.neurips.cc/paper_files/paper/2024/file/fb82011040977c7712409fbdb5456647-Paper-Conference.pdf},
 volume = {37},
 year = {2024}
}

@inproceedings{NEURIPS2025_0c38f547,
 author = {Su, Alex and Wang, Haozhe and Ren, Weiming and Lin, Fangzhen and Chen, Wenhu},
 booktitle = {Advances in Neural Information Processing Systems},
 doi = {10.52202/085713-0280},
 editor = {D. Belgrave and C. Zhang and H. Lin and R. Pascanu and P. Koniusz and M. Ghassemi and N. Chen},
 pages = {8222--8251},
 publisher = {Curran Associates, Inc.},
 title = {{Pixel Reasoner}: Incentivizing Pixel Space Reasoning via Curiosity-Driven Reinforcement Learning},
 url = {https://proceedings.neurips.cc/paper_files/paper/2025/file/0c38f54740062529aa4117a04b583f3c-Paper-Conference.pdf},
 volume = {38, Main Conference},
 year = {2025}
}

@inproceedings{ICLR2024_663bce02,
 author = {Lu, Pan and Bansal, Hritik and Xia, Tony and Liu, Jiacheng and Li, Chunyuan and Hajishirzi, Hannaneh  and Cheng, Hao and Chang, Kai-Wei and Galley, Michel and Gao, Jianfeng},
 booktitle = {International Conference on Learning Representations},
 editor = {B. Kim and Y. Yue and S. Chaudhuri and K. Fragkiadaki and M. Khan and Y. Sun},
 pages = {23439--23554},
 title = {{MathVista}: Evaluating Mathematical Reasoning of Foundation Models in Visual Contexts},
 url = {https://proceedings.iclr.cc/paper_files/paper/2024/file/663bce02a0050c4a11f1eb8a7f1429d3-Paper-Conference.pdf},
 volume = {2024},
 year = {2024}
}

@inproceedings{NEURIPS2024_ad0edc7d,
 author = {Wang, Ke and Pan, Junting and Shi, Weikang and Lu, Zimu and Ren, Houxing and Zhou, Aojun and Zhan, Mingjie and Li, Hongsheng},
 booktitle = {Advances in Neural Information Processing Systems},
 doi = {10.52202/079017-3014},
 editor = {A. Globerson and L. Mackey and D. Belgrave and A. Fan and U. Paquet and J. Tomczak and C. Zhang},
 pages = {95095--95169},
 publisher = {Curran Associates, Inc.},
 title = {Measuring Multimodal Mathematical Reasoning with {MATH-Vision} Dataset},
 url = {https://proceedings.neurips.cc/paper_files/paper/2024/file/ad0edc7d5fa1a783f063646968b7315b-Paper-Datasets_and_Benchmarks_Track.pdf},
 volume = {37},
 year = {2024}
}

@inproceedings{qiao-etal-2025-math,
    title = "{We-Math}: Does Your Large Multimodal Model Achieve Human-like Mathematical Reasoning?",
    author = "Qiao, Runqi  and
      Tan, Qiuna  and
      Dong, Guanting  and
      Wu, Minhui  and
      Sun, Chong  and
      Song, Xiaoshuai  and
      Wang, Jiapeng  and
      GongQue, Zhuoma  and
      Lei, Shanglin  and
      Zhang, YiFan  and
      Wei, Zhe  and
      Zhang, Miaoxuan  and
      Qiao, Runfeng  and
      Zong, Xiao  and
      Xu, Yida  and
      Yang, Peiqing  and
      Bao, Zhimin  and
      Diao, Muxi  and
      Li, Chen  and
      Zhang, Honggang",
    editor = "Che, Wanxiang  and
      Nabende, Joyce  and
      Shutova, Ekaterina  and
      Pilehvar, Mohammad Taher",
    booktitle = "Proceedings of the 63rd Annual Meeting of the {A}ssociation for {C}omputational {L}inguistics (Volume 1: Long Papers)",
    month = jul,
    year = "2025",
    address = "Vienna, Austria",
    publisher = "Association for Computational Linguistics",
    url = "https://aclanthology.org/2025.acl-long.983/",
    doi = "10.18653/v1/2025.acl-long.983",
    pages = "20023--20070",
    ISBN = "979-8-89176-251-0"
}

@InProceedings{Yue_2024_CVPR,
    author    = {Yue, Xiang and Ni, Yuansheng and Zhang, Kai and Zheng, Tianyu and Liu, Ruoqi and Zhang, Ge and Stevens, Samuel and Jiang, Dongfu and Ren, Weiming and Sun, Yuxuan and Wei, Cong and Yu, Botao and Yuan, Ruibin and Sun, Renliang and Yin, Ming and Zheng, Boyuan and Yang, Zhenzhu and Liu, Yibo and Huang, Wenhao and Sun, Huan and Su, Yu and Chen, Wenhu},
    title     = {{MMMU}: A Massive Multi-discipline Multimodal Understanding and Reasoning Benchmark for Expert {AGI}},
    booktitle = {Proceedings of the IEEE/CVF Conference on Computer Vision and Pattern Recognition (CVPR)},
    month     = {June},
    year      = {2024},
    pages     = {9556-9567}
}

@misc{xiao2024logicvistamultimodalllmlogical,
      title={{LogicVista}: Multimodal {LLM} Logical Reasoning Benchmark in Visual Contexts},
      author={Yijia Xiao and Edward Sun and Tianyu Liu and Wei Wang},
      year={2024},
      eprint={2407.04973},
      archivePrefix={arXiv},
      primaryClass={cs.AI},
      url={https://arxiv.org/abs/2407.04973},
}

@inproceedings{NEURIPS2025_2c84844a,
 author = {Wang, Haozhe and Qu, Chao and Huang, Zuming and Chu, Wei and Lin, Fangzhen and Chen, Wenhu},
 booktitle = {Advances in Neural Information Processing Systems},
 doi = {10.52202/085713-1037},
 editor = {D. Belgrave and C. Zhang and H. Lin and R. Pascanu and P. Koniusz and M. Ghassemi and N. Chen},
 pages = {30865--30891},
 publisher = {Curran Associates, Inc.},
 title = {{VL-Rethinker}: Incentivizing Self-Reflection of Vision-Language Models with Reinforcement Learning},
 url = {https://proceedings.neurips.cc/paper_files/paper/2025/file/2c84844a559e4f962752570bff456ae4-Paper-Conference.pdf},
 volume = {38, Main Conference},
 year = {2025}
}

@misc{su2026klearreasoneradvancingreasoningcapability,
      title={{Klear-Reasoner}: Advancing Reasoning Capability via Gradient-Preserving Clipping Policy Optimization},
      author={Zhenpeng Su and Leiyu Pan and Xue Bai and Dening Liu and Guanting Dong and Jiaming Huang and Minxuan Lv and Wenping Hu and Fuzheng Zhang and Kun Gai and Guorui Zhou},
      year={2026},
      eprint={2508.07629},
      archivePrefix={arXiv},
      primaryClass={cs.LG},
      url={https://arxiv.org/abs/2508.07629},
}

@misc{liu2026betterteachersupervisionenough,
      title={Is Better Teacher Supervision Enough? Unlocking Student-side Learning in Multimodal On-Policy Distillation},
      author={Siyuan Liu and Kanghui Tian and Yue Duan and Yutao He and Shangdong Yang and Jian Zhang and Yinghuan Shi},
      year={2026},
      eprint={2609.39120},
      archivePrefix={arXiv},
      primaryClass={cs.CV},
      url={https://arxiv.org/abs/2609.39120},
}

@misc{qiu2026opdahalinguisticmomentumvisual,
      title={{OPD-Aha}: From Linguistic Momentum to Visual Reflection in Multimodal On-Policy Distillation},
      author={Chenhao Qiu and Dawei Li and Yechao Zhang and Lei Gong and Zhen Tan},
      year={2026},
      eprint={2609.16459},
      archivePrefix={arXiv},
      primaryClass={cs.LG},
      url={https://arxiv.org/abs/2609.16459},
}

@misc{qwen3.5,
    title  = {{Qwen3.5}: Towards Native Multimodal Agents},
    author = {{Qwen Team}},
    month  = {February},
    year   = {2026},
    url    = {https://qwen.ai/blog?id=qwen3.5}
}

@misc{he2025skyworkopenreasoner1,
      title={{Skywork Open Reasoner} 1 Technical Report},
      author={Jujie He and Jiacai Liu and Chris Yuhao Liu and Rui Yan and Chaojie Wang and Peng Cheng and Xiaoyu Zhang and Fuxiang Zhang and Jiacheng Xu and Wei Shen and Siyuan Li and Liang Zeng and Tianwen Wei and Cheng Cheng and Bo An and Yang Liu and Yahui Zhou},
      year={2025},
      eprint={2505.22312},
      archivePrefix={arXiv},
      primaryClass={cs.LG},
      url={https://arxiv.org/abs/2505.22312},
}

@inproceedings{NEURIPS2025_1d27c01e,
 author = {Balunovic, Mislav and Dekoninck, Jasper and Petrov, Ivo and Jovanovi\'{c}, Nikola and Vechev, Martin},
 booktitle = {Advances in Neural Information Processing Systems},
 doi = {10.52202/085713-0679},
 editor = {D. Belgrave and C. Zhang and H. Lin and R. Pascanu and P. Koniusz and M. Ghassemi and N. Chen},
 pages = {},
 publisher = {Curran Associates, Inc.},
 title = {{MathArena}: Evaluating {LLMs} on Uncontaminated Math Competitions},
 url = {https://proceedings.neurips.cc/paper_files/paper/2025/file/1d27c01ebd3e3aebe226b44fc970d803-Paper-Datasets_and_Benchmarks_Track.pdf},
 volume = {38, Main Conference},
 year = {2025}
}

@misc{wu2026weakenstrengthenweakeninginducedonpolicy,
      title={Weaken to Strengthen: Weakening-Induced On-Policy Self-Distillation for Large Reasoning Models},
      author={Yecheng Wu and Song Han and Han Cai},
      year={2026},
      eprint={2610.38681},
      archivePrefix={arXiv},
      primaryClass={cs.AI},
      url={https://arxiv.org/abs/2610.38681},
}
}
\clearpage
\onecolumn
\setcounter{page}{1}
\renewcommand{\thepage}{S\arabic{page}}
\appendix
\setcounter{table}{0}
\setcounter{figure}{0}
\setcounter{equation}{0}
\renewcommand{\thetable}{S\arabic{table}}
\renewcommand{\thefigure}{S\arabic{figure}}
\renewcommand{\theequation}{S\arabic{equation}}
\renewcommand{\theHtable}{supp.\arabic{table}}
\renewcommand{\theHfigure}{supp.\arabic{figure}}
\renewcommand{\theHequation}{supp.\arabic{equation}}
\begingroup
\iftoggle{cvprfinal}{}{\nolinenumbers}
\begin{center}
\Large\textbf{\thetitle}\par
\vspace{0.5em}
\normalfont\Large Supplementary Material
\end{center}
\endgroup
\vspace{0.5em}
\renewcommand{\topfraction}{0.9}
\renewcommand{\textfraction}{0.1}
\renewcommand{\floatpagefraction}{0.8}
\setlength{\textfloatsep}{6pt plus 2pt minus 2pt}
\setlength{\floatsep}{10pt plus 2pt minus 2pt}
\setlength{\intextsep}{4pt plus 2pt minus 2pt}
\captionsetup{skip=4pt}
\makeatletter
\renewcommand\cvprsection{\@startsection{section}{1}{\z@}%
  {-8pt plus -2pt minus -2pt}{5pt}{\large\bf}}
\renewcommand\cvprsubsection{\@startsection{subsection}{2}{\z@}%
  {-6pt plus -2pt minus -2pt}{4pt}{\elvbf}}
\renewcommand\paragraph{\@startsection{paragraph}{4}{\z@}%
  {.5ex plus .25ex minus .15ex}{-1em}{\normalfont\normalsize\bfseries}}
\makeatother

This supplement describes the training and evaluation protocol (\cref{sec:main-eval-details}), analyzes accuracy anchors (\cref{sec:acc-supp}) and the composition of accuracy and efficiency (\cref{sec:comp-details}), and presents qualitative comparisons (\cref{sec:qualitative}).

\section{Implementation and Evaluation}
\label{sec:main-eval-details}

\subsection{Training and Anchor Scoring}
\label{sec:training-objective}

\paragraph{Models and data.}
Anchor-design experiments use Qwen3-VL-4B-Thinking~\cite{bai2025qwen3vltechnicalreport} and Qwen3.5-4B~\cite{qwen3.5}.
The final recipe covers Qwen3-VL students at 2B, 4B, and 8B and Qwen3.5 students at 2B, 4B, and 9B.
Each run samples 2,880 prompts from ViRL39K~\cite{NEURIPS2025_2c84844a} for visual training or the Skywork-OR1~\cite{he2025skyworkopenreasoner1} math subset for text controls.
We collect eight responses per prompt from the initial student, yielding 23,040 fixed trajectories.
We cache the frozen anchors' scores on these trajectories before optimizing the student.
\Cref{tab:supp-training} lists the shared settings and each student's final efficiency coefficient in \cref*{eq:combined-target}.

\begin{table}[!htbp]
\centering
\caption{\textbf{Training settings and final anchor configurations.} Each family's 4B model provides its concise signal. Joint training uses an accuracy weight of 1. Efficiency-only and joint models share the listed coefficient $\lambda$.}
\label{tab:supp-training}
\small
\setlength{\tabcolsep}{5pt}
\begin{tabular*}{\linewidth}{@{\extracolsep{\fill}}lrlr@{}}
\toprule
Setting & Value & Setting & Value \\
\midrule
Training prompts & 2,880 & Optimizer & AdamW \\
Responses per prompt & 8 & Learning rate & $2\times10^{-6}$ \\
Training response limit & 2,048 tokens & Cached candidate support & Top-16 + OTHER \\
Prompts per update & 32 & Target temperature $\alpha$ & 1 \\
Updates & 90 & & \\
\midrule
Student & $\lambda$ & Student & $\lambda$ \\
\midrule
Qwen3-VL-2B-Thinking & 1.714 & Qwen3.5-2B & 4.821 \\
Qwen3-VL-4B-Thinking & 2.830 & Qwen3.5-4B & 5.000 \\
Qwen3-VL-8B-Thinking & 1.634 & Qwen3.5-9B & 4.982 \\
\bottomrule
\end{tabular*}
\end{table}

\paragraph{Concise instruction.}
The positive concise scorer appends a newline and the following instruction to the ordinary user prompt:
``Think efficiently and avoid redundant re-checking; once you have verified the answer, stop and answer.''
The reference scorer and evaluation use the ordinary task prompt.
Both scorers use the same frozen checkpoint.

\paragraph{Cross-tokenizer scoring.}
For cross-family anchors, we align the student's cached trajectories with the anchor tokenizer through serialized byte-level token strings.
We construct the anchor's representation of the observed prefix by mapping each student token to one or more anchor tokens whose concatenated byte strings reproduce its bytes exactly.
The resulting prefix preserves the generated text, and its endpoint identifies the anchor-token boundary at which to score the next student action.

For each of the 16 cached student candidates $a$, we require an atomic mapping $\phi(a)$, defined as a single anchor token with the same byte string.
The positive and reference anchors evaluate $\phi(a)$ after the aligned prefix under their respective image and prompt conditions.
Their log-probability difference gives the projected signal $\Delta_t(a)=\log p_t^+(\phi(a))-\log p_t^-(\phi(a))$, where each probability is normalized over the corresponding anchor's full vocabulary.
Candidates without an atomic mapping receive zero log-ratio and therefore contribute no reweighting from that anchor pair.
We associate the projected signals with the original student candidates and combine them with the student's cached probabilities to form the offline target below.

\paragraph{Offline objective.}
We follow the frozen-rollout, tilted-target objective of Lightning Weave~\cite{wu2026lightningweaveimprovingaccuracyefficiency}.
The base model generates the rollout cache, and both anchors remain frozen.
At each position, the support $\mathcal{S}_t$ contains the 16 cached candidates and a residual bucket.
We write the base probabilities on this support as $b_t$.
The target in \cref*{eq:combined-target} is normalized over this support, with zero reward for the residual bucket and temperature one.
Let $p_{\theta,t}$ be the current student's distribution on the same support and $m_t$ the initial probability mass of the 16 explicit candidates.
The loss is
\begin{equation}
\mathcal{L}=\mathbb{E}_t\left[
\frac{1}{2m_t}\sum_{a\in\mathcal{S}_t} b_t(a)
\bigl(\log p_{\theta,t}(a)-\log q_{\lambda,t}(a)\bigr)^2
\right].
\end{equation}
We normalize probabilities over the full vocabulary before grouping tokens into the explicit candidates and residual bucket.
The same objective supports accuracy-only, efficiency-only, and combined targets.

\paragraph{Accuracy-anchor comparisons.}
The comparisons in \cref*{tab:post-anchors,tab:visual-anchors} use unit anchor weight and the shared target temperature $\alpha=1$.
Their MathVision evaluation uses seed 42.
The cropped-view and degraded-rollout variants place the visual supervision of Vision-OPD and S$^2$VOPD inside our offline distillation objective.

\paragraph{Training and inference lengths.}
Short training rollouts with longer evaluation generations are common in recent OPD methods~\cite{feng2026weaktostronggeneralizationdirectonpolicy,wu2026lightningopdefficientposttraining,wu2026lightningweaveimprovingaccuracyefficiency}.
Dense token-level supervision can improve the policy before an answer is complete, with effects extending beyond the training prefix~\cite{feng2026weaktostronggeneralizationdirectonpolicy}.
Direct-OPD and Lightning OPD report little or no accuracy gain from longer rollouts despite their higher generation, scoring, and optimization costs~\cite{feng2026weaktostronggeneralizationdirectonpolicy,wu2026lightningopdefficientposttraining}.
We cap training rollouts at 2,048 tokens and allow 40,960 at evaluation.

\paragraph{Visual and text compression.}
For the visual and text comparison in \cref*{tab:compression}, each student uses its own concise contrast with coefficient 5.
Qwen3.5-4B text training uses the evaluation-format prompt.
For this student, about 98\% of text training responses reach the 2,048-token limit, compared with about 69\% of visual responses.

\subsection{Benchmarks and Metrics}

\paragraph{Benchmark sets and sampling.}
\Cref{tab:benchmark-details} summarizes the evaluated sets and the number of responses used per question.
For repeated evaluations, we average correctness over responses within each question, then over questions.

\begin{table}[!htbp]
\centering
\captionsetup{skip=4pt,justification=raggedright,singlelinecheck=false}
\caption{\textbf{Benchmark sets and generation counts.} Protocols for the main visual results and text-compression controls. Samples are generated responses per question used in the reported score. We-Math groups contain a composite question and its component questions.}
\label{tab:benchmark-details}
\small
\setlength{\tabcolsep}{4pt}
\renewcommand{\arraystretch}{1.12}
\begin{tabular*}{\textwidth}{@{\extracolsep{\fill}}llccl@{}}
\toprule
Benchmark & Split or edition & Questions & Samples/question & Metric \\
\midrule
We-Math~\cite{qiao-etal-2025-math} & testmini & 1{,}674 & 1 & Score (Strict) \\
MMMU~\cite{Yue_2024_CVPR} & validation & 900 & 1 & Accuracy \\
LogicVista~\cite{xiao2024logicvistamultimodalllmlogical} & test & 447 & 1 & Accuracy \\
MathVista~\cite{ICLR2024_663bce02} & testmini & 1{,}000 & 1 & Accuracy \\
MathVision~\cite{NEURIPS2024_ad0edc7d} & full test & 3{,}040 & 1 & Accuracy \\
\midrule
AIME25~\cite{NEURIPS2025_1d27c01e} & 2025 set & 30 & 32 & Avg@32 accuracy \\
HMMT25~\cite{NEURIPS2025_1d27c01e} & February 2025 & 30 & 32 & Avg@32 accuracy \\
\bottomrule
\end{tabular*}
\end{table}

\paragraph{Visual benchmarks.}
We-Math evaluates multi-step visual mathematics through composite questions and their component questions.
The ViRL overlap filter removes 18 complete groups from testmini, leaving 507 groups and 1{,}674 queries.
A group receives a strict score of 1 when all answers are correct, 0.5 when every component answer is correct but the composite answer is wrong, and 0 otherwise.
We average this score over groups and report it as a percentage.
Token lengths are averaged over the 1{,}674 generated responses. MMMU covers expert multimodal understanding across 30 subjects, with 900 validation questions.
LogicVista evaluates visual logical reasoning on 447 questions after omitting one source record with an empty question and answer.
MathVista uses all 1{,}000 testmini questions spanning diverse visual mathematics tasks.
MathVision uses the full test set, whose L1--L5 difficulty levels contain 237, 738, 551, 830, and 684 questions, respectively.
The visual-fact diagnostic in \cref*{tab:visual-facts} uses 36 MathVision questions and eight responses per condition.

\paragraph{Text benchmarks.}
AIME25 uses the 30-problem \href{https://huggingface.co/datasets/math-ai/aime25}{\texttt{math-ai/aime25}} test set.
HMMT25 uses the 30 February 2025 problems from \href{https://huggingface.co/datasets/MathArena/hmmt_feb_2025}{\texttt{MathArena/hmmt\_feb\_2025}}.
Each benchmark has 32 responses per problem, totaling 960 responses per checkpoint, generated at temperature 0.6 and top-$p$ 0.95.

\paragraph{Averaging.}
The Avg. column in \cref*{tab:main} weights the five benchmark scores equally.
The Tokens column is the unweighted mean of the per-benchmark mean completion lengths, including any responses that reach the token limit.
Across-student summaries equally weight each student's accuracy gain and relative token reduction.

\paragraph{Decoding and scoring.}
The benchmark evaluations allow up to 40{,}960 output tokens.
Visual sampling uses temperature 1.0, top-$p$ 0.95, and top-$k$ 20.
The presence penalty is 0 for Qwen3-VL and 1.5 for Qwen3.5 checkpoints.
Public checkpoints use the corresponding base model's decoding settings.
Template choices are specified in \cref{sec:baseline-implementations}.
For the visual benchmarks, a frozen Qwen3.5-9B extractor operates with a 131{,}072-token context limit.
For every method on LogicVista, the extractor maps an unambiguous numerical answer matching an option to that option label.
The main results use this extractor.

\subsection{Baseline Implementations}
\label{sec:baseline-implementations}

\paragraph{Offline VCSD.}
We adapt VCSD to the shared offline training setting, retaining its original-versus-black contrast, plausibility truncation with $\beta=0.1$, and forward-KL distillation objective~\cite{liang2026visualcontrastiveselfdistillation}.
The rows labeled VCSD (offline) in \cref*{tab:main} use the shared rollout cache and 90-update schedule, a frozen teacher, native thinking templates, and cached Top-16 support.
The original VCSD implementation uses online rollouts and an EMA teacher.
We use a distillation temperature of $T=1$ for all students in the main benchmark comparison.

\paragraph{Public checkpoints.}
We evaluate VIG at 2B, 4B, and 8B, and BiPS at 8B~\cite{luo-etal-2026-vig,Zhang_2026_CVPR}.
VIG and BiPS use the corresponding Qwen3-VL-Thinking initialization and their native templates.
VIG's reported training data include MathVista testmini and LogicVista test, so its five-benchmark average includes results on these training splits.

\paragraph{OPD checkpoints.}
We evaluate the released Vision-OPD, S$^2$VOPD, and OPD-Aha checkpoints at 4B and 9B~\cite{yuan2026visionopdlearningfinedetails,li2026selfsupervisedvisualonpolicydistillation,qiu2026opdahalinguisticmomentumvisual}.
Evaluation uses the corresponding Qwen3.5 Base chat template with thinking enabled.

\section{Accuracy Anchor Analysis}
\label{sec:acc-supp}

\subsection{Post-training Signal Analysis}
\label{sec:acc-signal}

For each multimodal post-training pair, we rescore the same 4,000 cached training rollouts with the original and black images, keeping the text prefixes fixed.
Writing the resulting post-training log-ratios as $\Delta_{\mathrm{real}}$ and $\Delta_{\mathrm{black}}$, we separate image-dependent and image-independent components,
\begin{equation}
\Delta_{\mathrm{real}}
=\underbrace{\Delta_{\mathrm{real}}-\Delta_{\mathrm{black}}}_{\Delta_{\mathrm{img}}}
+\underbrace{\Delta_{\mathrm{black}}}_{\Delta_{\mathrm{ind}}}.
\label{eq:acc-decomposition}
\end{equation}
On sampled-token positions, we measure the image-dependent share as $\eta=100\|\Delta_{\mathrm{img}}\|_1/(\|\Delta_{\mathrm{img}}\|_1+\|\Delta_{\mathrm{ind}}\|_1)$.
We also compute $\rho$, the pooled Pearson correlation of $\Delta_{\mathrm{img}}$ with the student's original-versus-black log-ratio.
\Cref{tab:anchor-signal} reports both measurements.
The Qwen3.5-9B pair aligns more closely with the image contrast of Qwen3.5-4B than with that of Qwen3-VL-4B-Thinking, consistent with its stronger accuracy transfer to Qwen3.5-4B.

\begin{table}[!htbp]
\centering
\captionsetup{skip=4pt,justification=raggedright,singlelinecheck=false}
\caption{\textbf{Image dependence of post-training anchors.} $\eta$ is the image-dependent share of the total absolute component magnitude (\%). $\rho$ is its correlation with the student's original/black contrast. Image-independent components dominate the post-training signals on both students.}
\label{tab:anchor-signal}
\small
\setlength{\tabcolsep}{8pt}
\renewcommand{\arraystretch}{1.12}
\begin{tabular}{lrrrr}
\toprule
& \multicolumn{2}{c}{Qwen3-VL-4B-Thinking} & \multicolumn{2}{c}{Qwen3.5-4B} \\
\cmidrule(lr){2-3}\cmidrule(lr){4-5}
Post-training pair & $\eta$ & $\rho$ & $\eta$ & $\rho$ \\
\midrule
Qwen3.5-9B & 28.3 & 0.11 & 31.4 & 0.38 \\
MMFineReason-2B & 25.2 & 0.19 & 25.1 & 0.05 \\
\bottomrule
\end{tabular}
\end{table}

\subsection{Visual-Fact Diagnostic}

We select 40 MathVision testmini questions that Qwen3-VL-4B-Thinking misses in all six selection responses.
After removing one defective answer annotation and three questions without usable visual descriptions, 36 questions remain.
We use Claude Opus 5.5 to generates the descriptions.
Both students are evaluated on these questions under original-image, description-only, and image-plus-description conditions, with eight new responses per condition.
\Cref{tab:visual-recovery} complements the response-level accuracy in \cref*{tab:visual-facts} with question-level recovery counts.

\begin{table}[!htbp]
\centering
\captionsetup{skip=4pt,justification=raggedright,singlelinecheck=false}
\caption{\textbf{Question-level recovery with generated visual descriptions.} Recovered questions among the 36 selected cases. Recovery requires at least four correct answers in eight responses. Adding descriptions increases recovery for both students.}
\label{tab:visual-recovery}
\small
\setlength{\tabcolsep}{8pt}
\begin{tabular*}{\linewidth}{@{\extracolsep{\fill}}lrr@{}}
\toprule
Student & Original image & Image + description \\
\midrule
Qwen3-VL-4B-Thinking & 0 & 33 \\
Qwen3.5-4B & 11 & 33 \\
\bottomrule
\end{tabular*}
\end{table}

\subsection{Additional Visual-Anchor Comparisons}

\begin{table}[!t]
\centering
\captionsetup{skip=4pt,justification=raggedright,singlelinecheck=false}
\caption{\textbf{Image and encoder contrasts across five benchmarks.} Accuracy (Acc., \%) and mean output tokens (Tok., k), averaged equally across benchmarks. Base and original/black + concise rows use the results in \cref*{tab:main}. The remaining ablations use the original grading protocol. Combined models share the concise source and coefficient within each student. Both anchors improve mean accuracy over Base, and original/black yields higher joint-training accuracy on three of five students.}
\label{tab:pruning-suite}
\small
\setlength{\tabcolsep}{2pt}
\setlength{\aboverulesep}{0.3ex}
\setlength{\belowrulesep}{0.4ex}
\renewcommand{\arraystretch}{0.96}
\begin{tabular}{>{\raggedright\arraybackslash}p{\dimexpr.24\linewidth-2\tabcolsep\relax}*{12}{>{\centering\arraybackslash}p{\dimexpr.063333333\linewidth-2\tabcolsep\relax}}}
\toprule
\multirow{2}{*}{Method} & \multicolumn{2}{c}{We-Math} & \multicolumn{2}{c}{MMMU} & \multicolumn{2}{c}{LogicVista} & \multicolumn{2}{c}{MathVista} & \multicolumn{2}{c}{MathVision} & \multicolumn{2}{c}{Average} \\
\cmidrule(lr){2-3}\cmidrule(lr){4-5}\cmidrule(lr){6-7}\cmidrule(lr){8-9}\cmidrule(lr){10-11}\cmidrule(lr){12-13}
& Acc.$\uparrow$ & Tok.$\downarrow$ & Acc.$\uparrow$ & Tok.$\downarrow$ & Acc.$\uparrow$ & Tok.$\downarrow$ & Acc.$\uparrow$ & Tok.$\downarrow$ & Acc.$\uparrow$ & Tok.$\downarrow$ & Acc.$\uparrow$ & Tok.$\downarrow$ \\
\midrule
\multicolumn{13}{l}{\textit{Qwen3-VL-2B-Thinking}} \\
Base & 52.17 & 8.00 & 59.44 & 9.09 & 54.96 & 8.98 & 71.40 & 3.98 & 46.94 & 17.65 & 56.98 & 9.54 \\
Original/black & 57.69 & 8.24 & 58.67 & 10.17 & 55.26 & 10.30 & 74.30 & 3.78 & 48.12 & 19.47 & 58.81 & 10.39 \\
Pruned encoder & 58.58 & 8.30 & 59.89 & 10.97 & 53.69 & 11.66 & 71.75 & 4.26 & 48.88 & 21.17 & 58.56 & 11.27 \\
Original/black + concise & 56.90 & 5.80 & 57.78 & 8.35 & 55.70 & 8.43 & 73.05 & 2.94 & 47.89 & 16.54 & 58.27 & 8.41 \\
Pruned encoder + concise & 55.33 & 6.56 & 59.56 & 9.34 & 58.17 & 9.36 & 73.80 & 3.21 & 47.83 & 18.73 & 58.94 & 9.44 \\
\midrule
\multicolumn{13}{l}{\textit{Qwen3-VL-4B-Thinking}} \\
Base & 66.86 & 5.87 & 69.22 & 7.27 & 62.79 & 7.52 & 76.30 & 3.79 & 62.17 & 15.14 & 67.47 & 7.92 \\
Original/black & 68.93 & 6.00 & 68.78 & 7.64 & 66.44 & 8.50 & 78.00 & 3.87 & 63.36 & 17.59 & 69.10 & 8.72 \\
Pruned encoder & 68.15 & 5.90 & 70.00 & 7.63 & 66.44 & 8.43 & 78.90 & 3.76 & 63.45 & 17.05 & 69.39 & 8.55 \\
Original/black + concise & 67.55 & 3.50 & 70.22 & 5.24 & 64.21 & 5.64 & 79.45 & 2.00 & 64.14 & 11.77 & 69.12 & 5.63 \\
Pruned encoder + concise & 67.95 & 3.08 & 69.78 & 5.19 & 63.76 & 5.71 & 79.15 & 1.89 & 63.55 & 11.54 & 68.84 & 5.48 \\
\midrule
\multicolumn{13}{l}{\textit{Qwen3-VL-8B-Thinking}} \\
Base & 65.88 & 4.08 & 72.11 & 5.65 & 64.95 & 6.01 & 79.90 & 2.31 & 64.24 & 14.01 & 69.42 & 6.41 \\
Original/black & 71.20 & 4.14 & 73.11 & 5.79 & 66.89 & 6.53 & 81.85 & 2.42 & 67.57 & 14.58 & 72.12 & 6.69 \\
Pruned encoder & 70.81 & 3.69 & 72.22 & 5.76 & 68.90 & 5.66 & 79.90 & 2.09 & 66.58 & 13.39 & 71.68 & 6.12 \\
Original/black + concise & 70.02 & 3.03 & 73.00 & 4.88 & 66.82 & 5.15 & 80.40 & 1.91 & 66.35 & 11.65 & 71.32 & 5.32 \\
Pruned encoder + concise & 68.34 & 2.80 & 71.67 & 4.80 & 64.43 & 4.86 & 80.15 & 1.69 & 65.95 & 10.52 & 70.11 & 4.93 \\
\midrule
\multicolumn{13}{l}{\textit{Qwen3.5-2B}} \\
Base & 60.95 & 12.58 & 57.33 & 13.37 & 53.54 & 14.53 & 75.70 & 7.09 & 44.47 & 23.90 & 58.40 & 14.29 \\
Original/black & 63.21 & 14.20 & 60.67 & 13.84 & 56.38 & 15.79 & 77.45 & 7.02 & 46.12 & 26.22 & 60.77 & 15.41 \\
Pruned encoder & 63.41 & 13.24 & 60.00 & 13.74 & 56.38 & 14.77 & 77.10 & 6.68 & 47.01 & 25.49 & 60.78 & 14.78 \\
Original/black + concise & 63.71 & 9.58 & 62.00 & 11.08 & 54.14 & 11.40 & 76.90 & 4.79 & 47.57 & 21.58 & 60.86 & 11.69 \\
Pruned encoder + concise & 63.12 & 8.70 & 61.33 & 10.49 & 55.03 & 10.81 & 77.25 & 4.74 & 47.76 & 20.79 & 60.90 & 11.11 \\
\midrule
\multicolumn{13}{l}{\textit{Qwen3.5-4B}} \\
Base & 80.57 & 7.72 & 74.78 & 7.68 & 72.11 & 9.38 & 83.60 & 4.44 & 73.22 & 14.72 & 76.86 & 8.79 \\
Original/black & 81.36 & 7.85 & 75.22 & 7.77 & 69.80 & 9.13 & 85.60 & 4.28 & 75.76 & 15.31 & 77.55 & 8.87 \\
Pruned encoder & 83.04 & 7.56 & 76.00 & 7.84 & 73.60 & 9.37 & 84.55 & 4.02 & 75.53 & 15.16 & 78.54 & 8.79 \\
Original/black + concise & 80.18 & 5.12 & 74.33 & 5.69 & 74.12 & 6.56 & 85.65 & 2.78 & 75.69 & 11.73 & 78.00 & 6.37 \\
Pruned encoder + concise & 79.68 & 4.77 & 76.89 & 5.65 & 70.02 & 6.43 & 84.45 & 2.67 & 74.80 & 11.75 & 77.17 & 6.25 \\
\bottomrule
\end{tabular}
\end{table}

\paragraph{Pruned-encoder construction.}
We pair the intact base model with a copy whose vision encoder is magnitude-pruned, following the weak-anchor idea of WISD~\cite{wu2026weakenstrengthenweakeninginducedonpolicy}.
Both models score the same image and text prefix.
For every attention and MLP linear matrix in the vision encoder, we divide each row into consecutive groups of 128 input columns and retain weights whose magnitude exceeds one third of the group's maximum magnitude.
The same rule applies to a final partial group, and each row is rescaled to its original $\ell_2$ norm.
Biases, normalization layers, the language model, and visual mergers retain their original values.
Both scoring models are frozen, and training starts from the intact student.

\paragraph{Accuracy-only training.}
\Cref{tab:pruning-suite} compares the two contrasts across five students and five benchmarks.
Both improve the five-benchmark mean accuracy over Base for every student.
Averaged across students, original/black supervision and the pruned-encoder alternative achieve similar accuracy at $67.67\%$ and $67.79\%$, respectively.

\paragraph{Joint training.}
With the concise source and coefficient fixed within each student, original/black supervision yields higher five-benchmark mean accuracy on three of the five students.
Its accuracy is $0.32$ points higher on average, with similar response lengths to the pruned-encoder combinations.
These results support original/black supervision as the accuracy anchor for joint accuracy and efficiency training.

\section{Composition of Accuracy and Efficiency}
\label{sec:comp-details}

\subsection{Signal Profiles}

\paragraph{Anchors and sampling.}
\Cref*{fig:composition} compares Qwen3-4B with Qwen3-VL-4B-Thinking and Qwen3.5-4B.
The text recipe uses Qwen3-8B-Base/Klear-Reasoner-8B for accuracy and DeepSeek-R1-Distill-Qwen-1.5B/DECS-1.5B for efficiency~\cite{wu2026lightningweaveimprovingaccuracyefficiency}, using byte-exact alignment of student prefixes.
The visual recipes use original-versus-black and own-concise contrasts.

We retain positions after token 16 and before the closing thinking delimiter within the first 2{,}048 tokens, requiring a maximum student probability $\leq0.95$ and at least two candidates with probability $\geq0.01$.
The visual profiles use all eligible positions from one initial-student rollout per training prompt (2{,}880 prompts).
The text profile samples up to 64 positions uniformly per rollout, with one rollout per prompt from a fixed set of 32 prompts.

\paragraph{Position of signal energy.}
For signal $S\in\{A,E\}$, define $V_{S,it}=\operatorname{Var}_{a\sim b_{it}}[\Delta_S(a)]$ under the student distribution over the 16 cached candidates and residual bucket, whose anchor reward is zero.
Weighting prompts equally and their $n_i$ retained positions equally, the cumulative energy share before position $g$ is
\begin{equation}
K_S(g)=\frac{\sum_i n_i^{-1}\sum_{t<g}V_{S,it}}{\sum_i n_i^{-1}\sum_t V_{S,it}}.
\label{eq:position-share}
\end{equation}
The gray reference curve replaces $V_{S,it}$ with one.

\paragraph{Activity overlap.}
Overlap is the cosine between vectors with entries $\sqrt{V_{A,it}/n_i}$ and $\sqrt{V_{E,it}/n_i}$.
We use up to 64 uniformly sampled eligible positions per rollout from 32 prompts, sharing visual prompts sampled with seed 42 across students.
\Cref{tab:signal-profiles} shows that visual accuracy energy concentrates more strongly in the opening than efficiency energy, with lower activity overlap than in the text recipe.

\begin{table}[!htbp]
\centering
\captionsetup{skip=4pt,justification=raggedright,singlelinecheck=false}
\caption{\textbf{Position and overlap of anchor signals.} Position and energy shares (\%) in the first 256 of the 2,048 analyzed tokens. Position share counts eligible positions. Activity overlap uses the common 32-prompt diagnostic. Visual accuracy energy concentrates in the opening, and visual signal pairs have lower overlap than the text pair.}
\label{tab:signal-profiles}
\small
\setlength{\tabcolsep}{5pt}
\renewcommand{\arraystretch}{1.05}
\begin{tabular*}{\linewidth}{@{\extracolsep{\fill}}lrrrr@{}}
\toprule
Student & Position share & Accuracy energy & Efficiency energy & Overlap \\
\midrule
Qwen3-4B (text) & 11 & 13 & 9 & 0.693 \\
Qwen3-VL-4B-Thinking & 17 & 51 & 34 & 0.560 \\
Qwen3.5-4B & 20 & 49 & 27 & 0.555 \\
\bottomrule
\end{tabular*}
\end{table}

\subsection{Joint Training across Students}

\Cref{tab:joint-training} extends the joint and single-objective comparison in \cref*{tab:composition} to all six students, using the settings in \cref{sec:main-eval-details}.
Joint training largely retains accuracy-only performance while approaching efficiency-only response lengths across model sizes.

\begin{table}[!htbp]
\centering
\captionsetup{skip=4pt,justification=raggedright,singlelinecheck=false}
\caption{\textbf{Joint training across six students.} MathVision accuracy (Acc., \%) and mean output tokens (Tok., k). Efficiency-only and joint models share the concise source and coefficient. $\Delta$Acc. is joint minus accuracy-only accuracy in percentage points, computed before rounding. Joint training improves accuracy over efficiency-only training for every student while using fewer tokens than accuracy-only training.}
\label{tab:joint-training}
\small
\setlength{\tabcolsep}{4pt}
\renewcommand{\arraystretch}{1.05}
\begin{tabular*}{\linewidth}{@{\extracolsep{\fill}}lrrrrrrr@{}}
\toprule
\multirow{2}{*}{Student} & \multicolumn{2}{c}{Accuracy only} & \multicolumn{2}{c}{Efficiency only} & \multicolumn{2}{c}{Joint} & \multirow{2}{*}{$\Delta$Acc.} \\
\cmidrule(lr){2-3}\cmidrule(lr){4-5}\cmidrule(lr){6-7}
& Acc.$\uparrow$ & Tok.$\downarrow$ & Acc.$\uparrow$ & Tok.$\downarrow$ & Acc.$\uparrow$ & Tok.$\downarrow$ & \\
\midrule
Qwen3-VL-2B-Thinking & 48.12 & 19.5 & 46.91 & 15.7 & 47.89 & 16.5 & $-0.23$ \\
Qwen3-VL-4B-Thinking & 63.36 & 17.6 & 62.14 & 10.6 & 64.14 & 11.8 & $+0.79$ \\
Qwen3-VL-8B-Thinking & 67.57 & 14.6 & 64.14 & 10.6 & 66.35 & 11.6 & $-1.22$ \\
\midrule
Qwen3.5-2B & 46.12 & 26.2 & 42.07 & 20.6 & 47.57 & 21.6 & $+1.45$ \\
Qwen3.5-4B & 75.76 & 15.3 & 72.37 & 11.1 & 75.69 & 11.7 & $-0.07$ \\
Qwen3.5-9B & 79.47 & 13.6 & 77.73 & 10.9 & 80.20 & 11.1 & $+0.72$ \\
\bottomrule
\end{tabular*}
\end{table}

\section{Limitations and Future Directions}
\label{sec:limits}

\paragraph{Model scale.}
Computational constraints currently restrict our evaluation to reasoning VLMs with fewer than 10B parameters.
We plan to extend the study to larger models to examine how the accuracy and efficiency gains scale with model capacity.

\paragraph{Further efficiency gains.}
As in Lightning Weave~\cite{wu2026lightningweaveimprovingaccuracyefficiency}, our token reductions leave room for further improvement.
Future work will explore more effective efficiency signals to further advance the accuracy--efficiency frontier by reducing response length while preserving visual accuracy.

\section{Qualitative Comparisons}
\label{sec:qualitative}

Within each example, compared models share the image, tokenized prompt, sampling seed, and generation settings.
Panels show response excerpts with omissions marked.
Headers report correctness and full output token counts, including thinking and final answers.

\paragraph{Combining accuracy and efficiency.}
\Cref{fig:qual-gallery-1,fig:qual-gallery-2,fig:qual-gallery-3} present selected examples in which joint models retain the correct answers of accuracy-only models, correct efficiency-only errors, and use fewer tokens than either single-objective model.

\paragraph{Comparing public baselines.}
\Cref{fig:qual-baseline-gallery-1,fig:qual-baseline-gallery-2,fig:qual-baseline-gallery-3,fig:qual-baseline-gallery-4} present eight additional selected MMMU examples comparing \method with Base, VCSD, and VIG or OPD-Aha.
\method answers correctly with fewer tokens than every baseline in these examples.

\clearpage
\noindent\begin{minipage}{\textwidth}
\centering
\includegraphics[width=\linewidth]{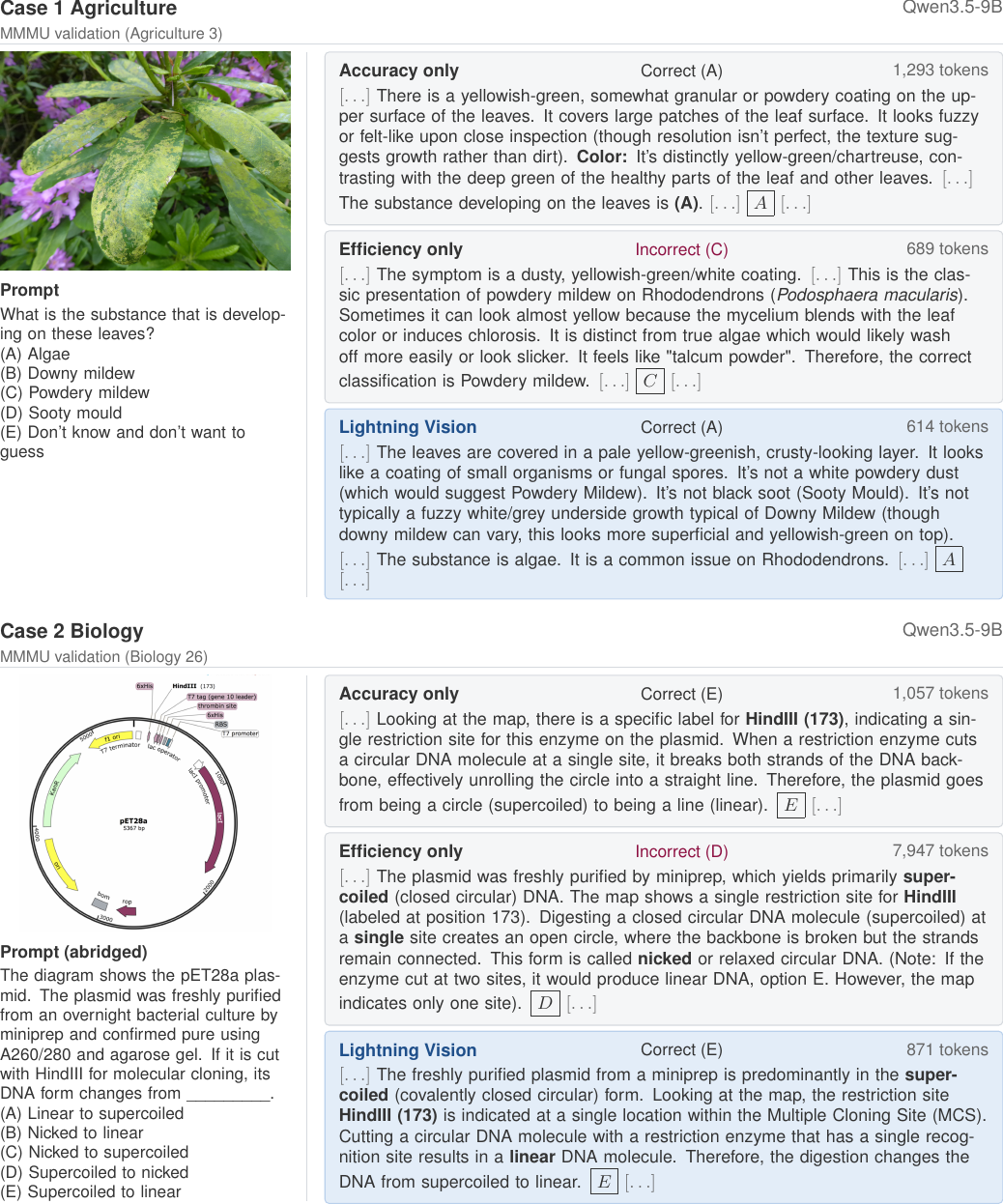}
\captionsetup{hypcap=false,skip=5pt,justification=raggedright,singlelinecheck=false}
\captionof{figure}{\textbf{Agriculture and molecular biology.} The joint model distinguishes algae from powdery mildew and identifies plasmid linearization at a single restriction site, correcting the efficiency-only errors. The molecular-biology prompt is abridged.}
\label{fig:qual-gallery-1}
\end{minipage}\par

\clearpage
\noindent\begin{minipage}{\textwidth}
\centering
\includegraphics[width=\linewidth]{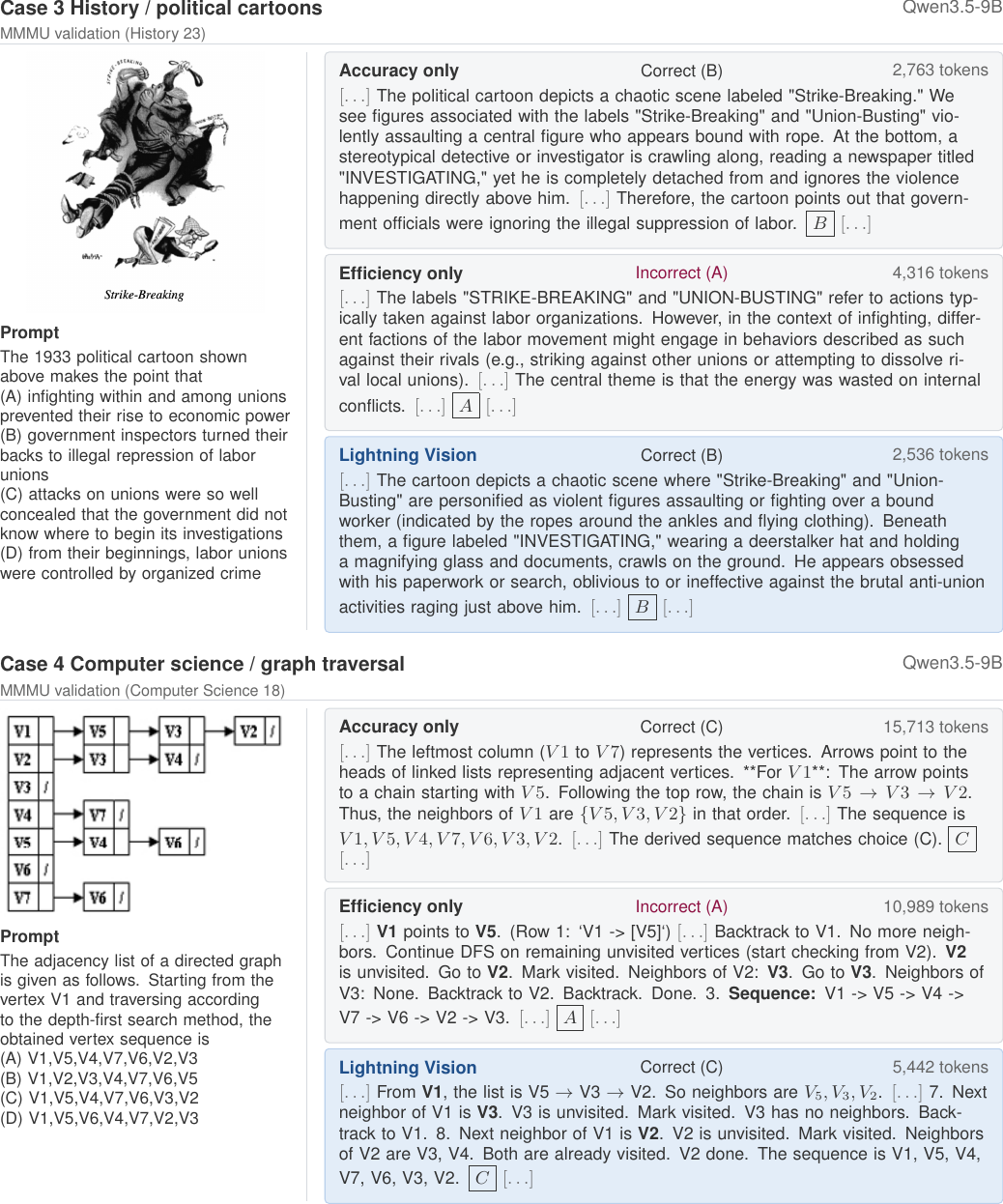}
\captionsetup{hypcap=false,skip=5pt,justification=raggedright,singlelinecheck=false}
\captionof{figure}{\textbf{Political cartoons and graph traversal.} The joint model recognizes the inspector's inaction and follows the full adjacency list. Efficiency-only reasoning instead attributes the cartoon to union infighting and misses neighbors when traversing the graph.}
\label{fig:qual-gallery-2}
\end{minipage}\par

\clearpage
\noindent\begin{minipage}{\textwidth}
\centering
\includegraphics[width=\linewidth]{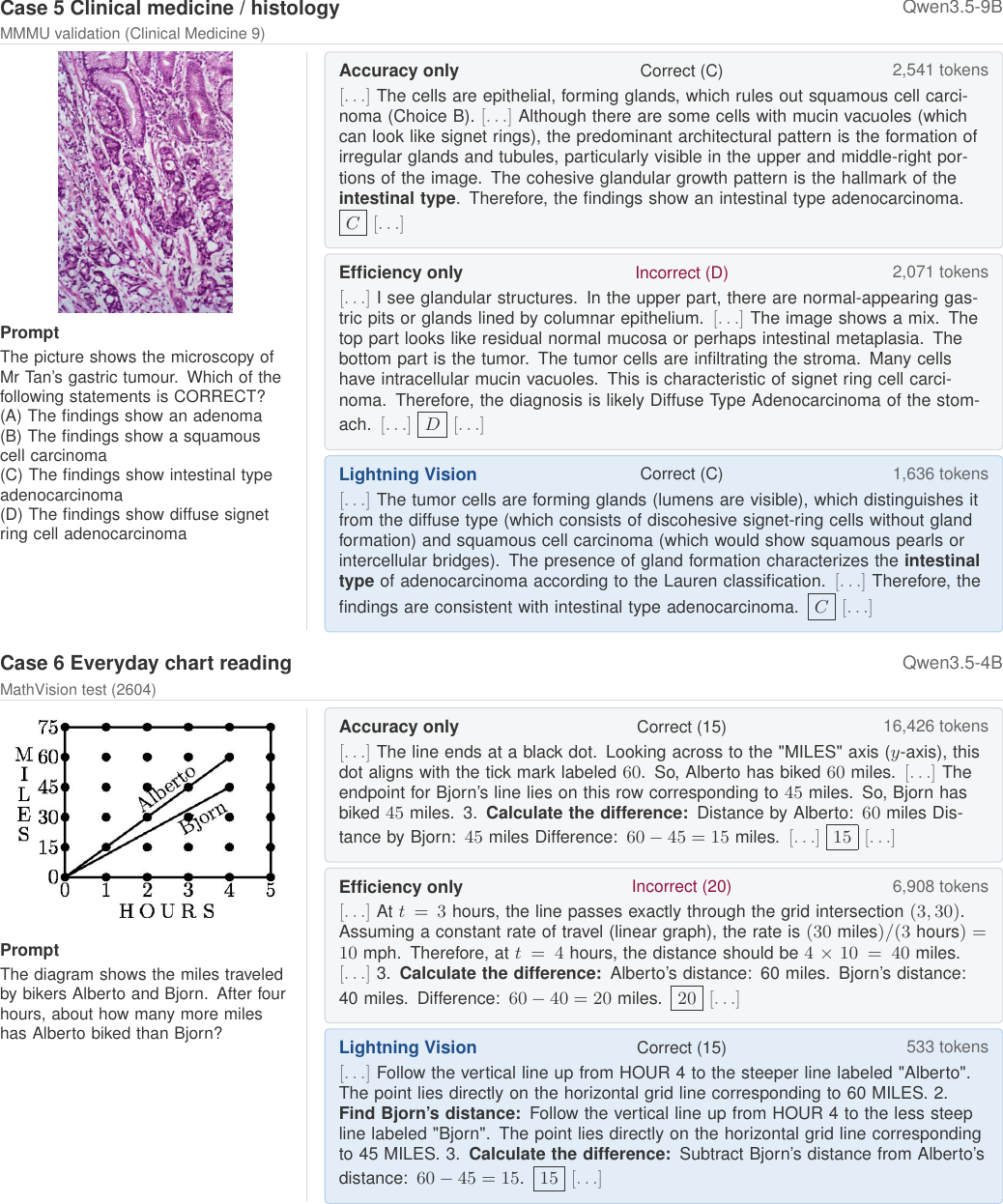}
\captionsetup{hypcap=false,skip=5pt,justification=raggedright,singlelinecheck=false}
\captionof{figure}{\textbf{Histology and everyday chart reading.} The joint model uses gland formation to distinguish tumor types. The chart-reading case expands \cref*{fig:qualitative} with longer excerpts, showing how efficiency-only reasoning uses a three-hour reading for a four-hour question.}
\label{fig:qual-gallery-3}
\end{minipage}\par

\clearpage
\noindent\begin{minipage}{\textwidth}
\centering
\includegraphics[width=\linewidth]{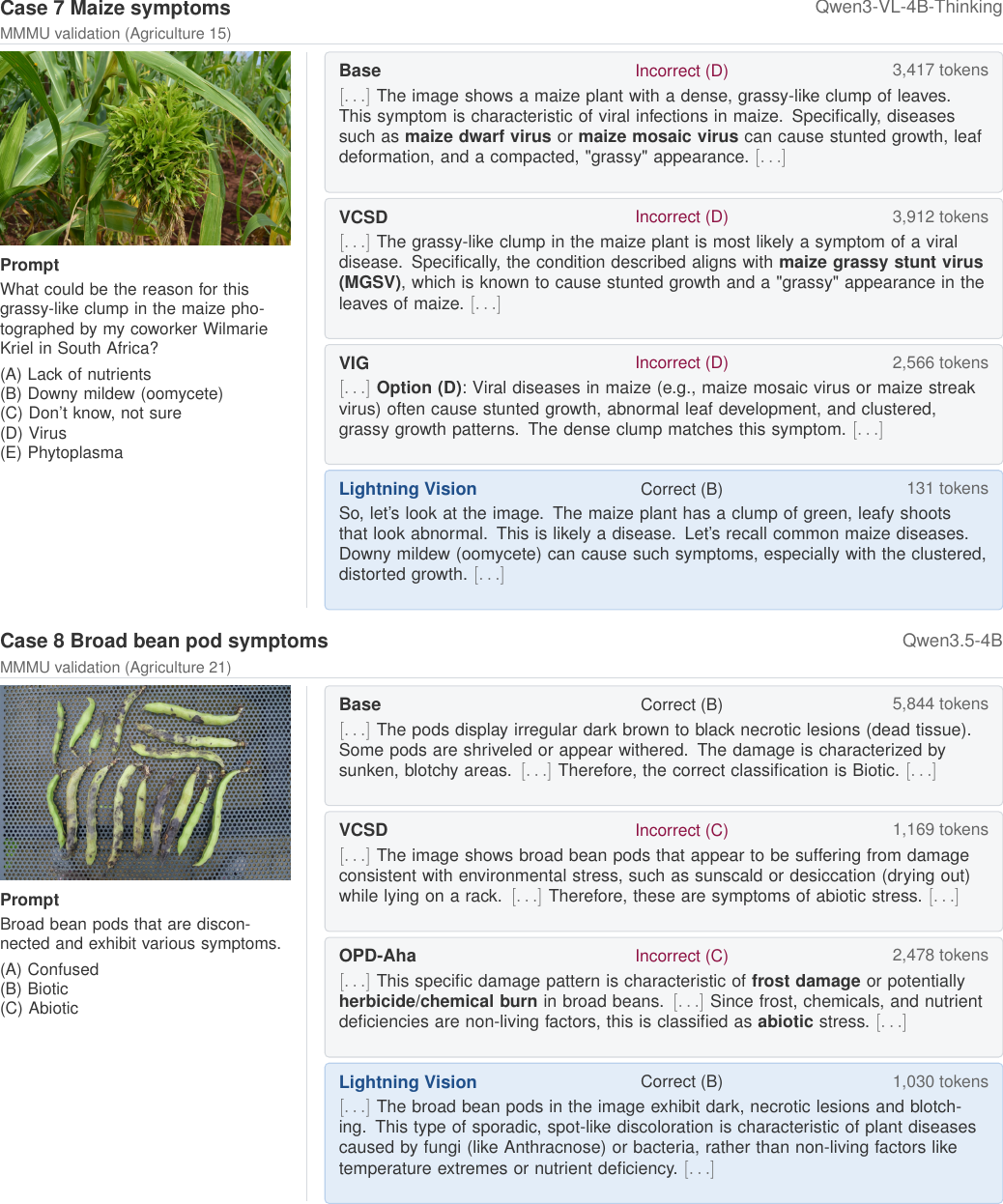}
\captionsetup{hypcap=false,skip=5pt,justification=raggedright,singlelinecheck=false}
\captionof{figure}{\textbf{Plant symptoms across two model families.} \method identifies downy mildew in maize and biotic damage in bean pods. VCSD and the public baselines instead predict a viral disease in the first case and abiotic stress in the second.}
\label{fig:qual-baseline-gallery-1}
\end{minipage}\par

\clearpage
\noindent\begin{minipage}{\textwidth}
\centering
\includegraphics[width=\linewidth]{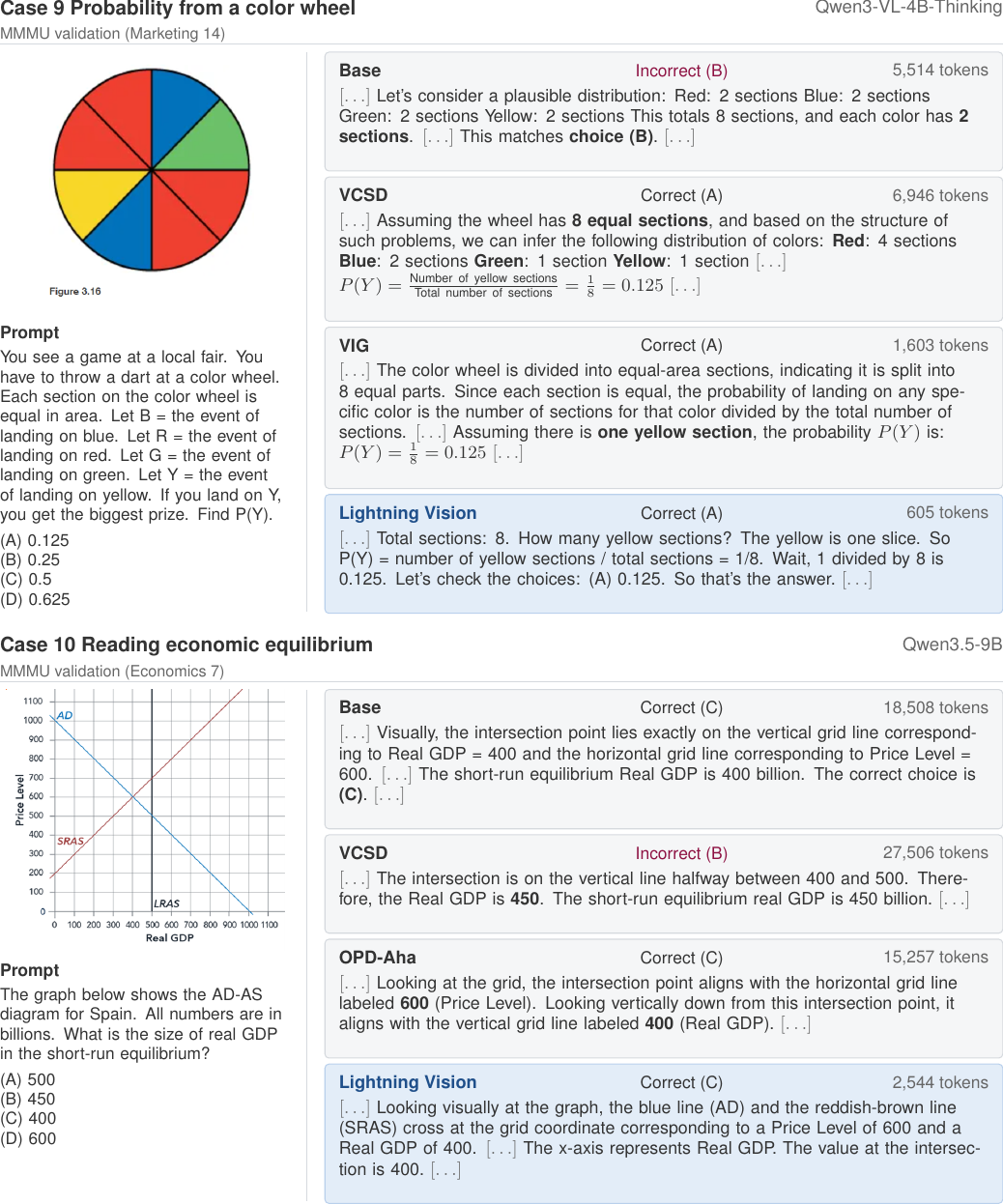}
\captionsetup{hypcap=false,skip=5pt,justification=raggedright,singlelinecheck=false}
\captionof{figure}{\textbf{Probability and economic chart reading.} \method counts the yellow sector and reads equilibrium GDP from the curve intersection. Base assumes equal color frequencies in the wheel, while VCSD mislocates the economic equilibrium.}
\label{fig:qual-baseline-gallery-2}
\end{minipage}\par

\clearpage
\noindent\begin{minipage}{\textwidth}
\centering
\includegraphics[width=\linewidth]{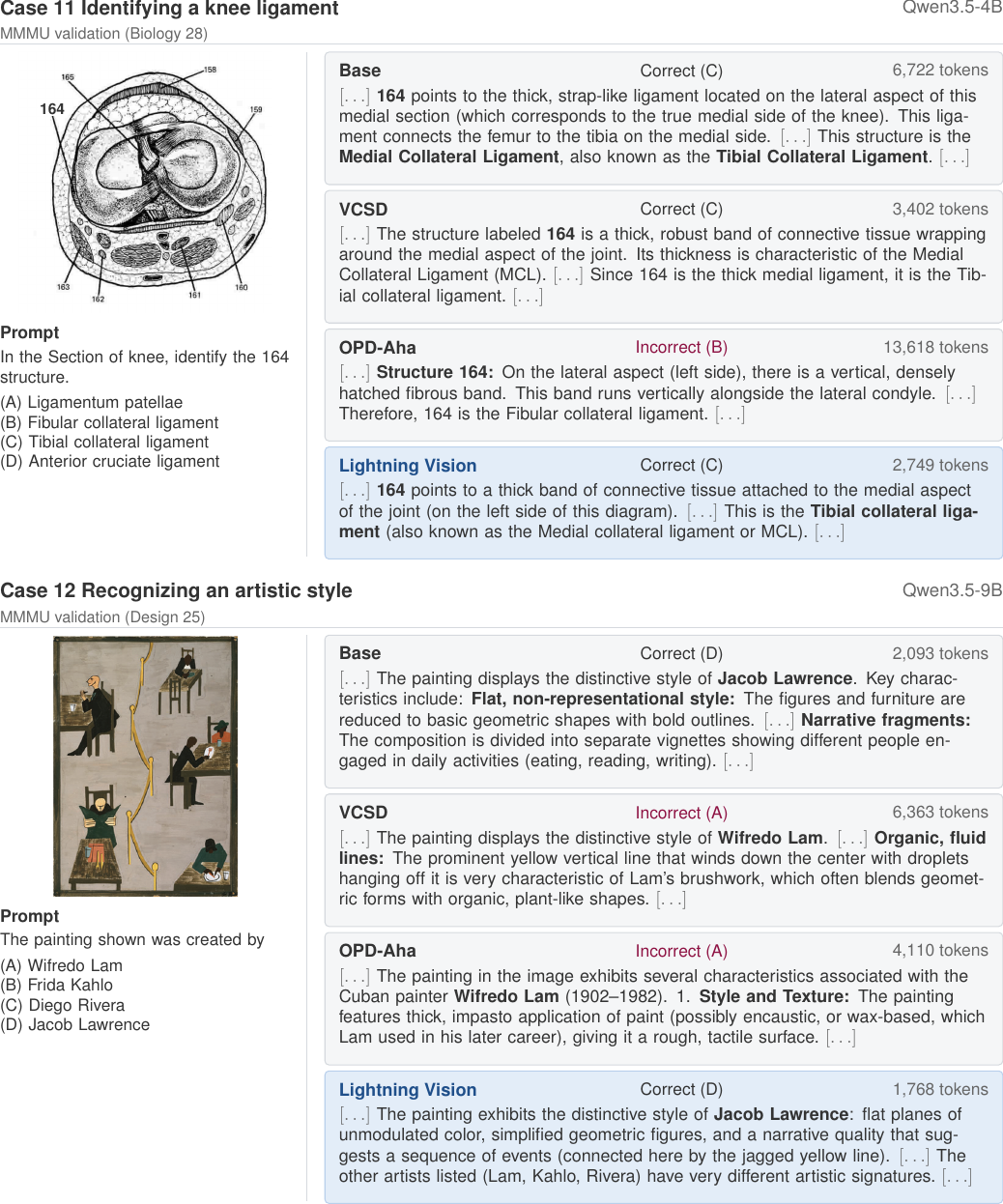}
\captionsetup{hypcap=false,skip=5pt,justification=raggedright,singlelinecheck=false}
\captionof{figure}{\textbf{Anatomy and artistic style.} \method identifies the marked medial ligament and Jacob Lawrence's geometric style, while OPD-Aha selects a lateral ligament and Wifredo Lam.}
\label{fig:qual-baseline-gallery-3}
\end{minipage}\par

\clearpage
\noindent\begin{minipage}{\textwidth}
\centering
\includegraphics[width=\linewidth]{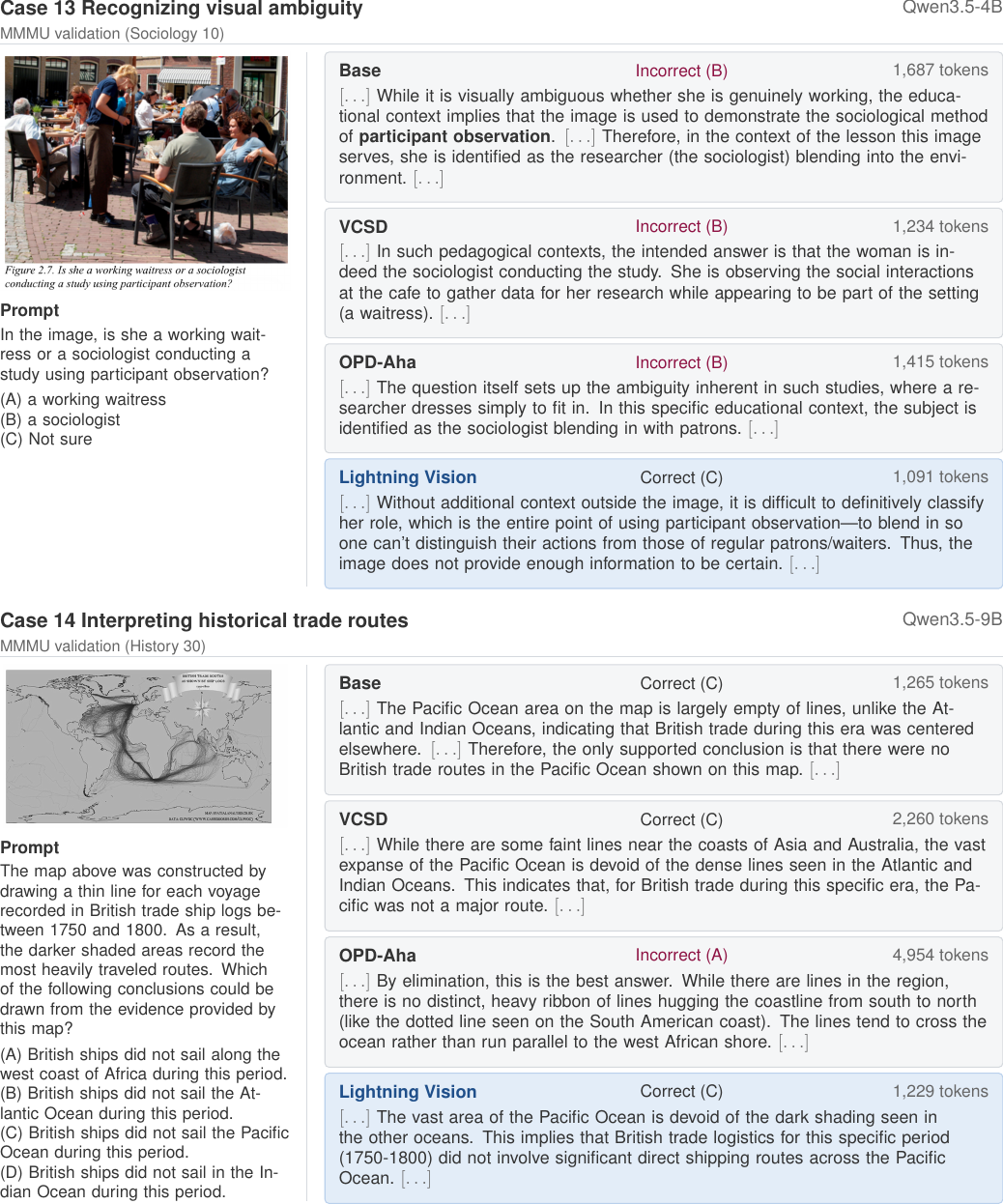}
\captionsetup{hypcap=false,skip=5pt,justification=raggedright,singlelinecheck=false}
\captionof{figure}{\textbf{Social context and historical trade routes.} \method recognizes that the woman's role cannot be determined from the image, while the baselines infer a role from assumed context. On the trade map, it identifies the absence of Pacific routes, while OPD-Aha selects the West African coast.}
\label{fig:qual-baseline-gallery-4}
\end{minipage}\par

\end{document}